\pdfoutput=1
\PassOptionsToPackage{shortlabels}{enumitem}
\documentclass[11pt, a4paper]{include/gdm_format}
\usepackage[authoryear, sort&compress, round]{natbib}

\usepackage{xcolor}
\usepackage{colortbl}
\usepackage{graphicx}
\usepackage{microtype}
\usepackage{booktabs}
\usepackage{array}
\usepackage{longtable}
\usepackage{float}
\usepackage[section]{placeins}
\usepackage{amsmath}
\usepackage{amssymb}
\usepackage{etoc}
\usepackage{hyperref}
\usepackage{url}
\usepackage{array,tabularx,colortbl}

\let\cite\citep
\addto\extrasenglish{%
  \renewcommand{\subsectionautorefname}{Section}%
}

\makeatletter
\def\autosim@checksubapp#1#2\@nil{%
  \ifnum`#1>64
    \edef\HyRef@currentHtag{\noexpand\appendixautorefname\noexpand~}%
  \else
    \edef\HyRef@currentHtag{\noexpand\subsectionautorefname\noexpand~}%
  \fi
}
\AtBeginDocument{%
  \let\autosim@orig@testreftype\HyRef@testreftype
  \def\HyRef@testreftype#1.#2\\{%
    \def\autosim@t{#1}\def\autosim@sub{subsection}\def\autosim@subsub{subsubsection}%
    \ifx\autosim@t\autosim@sub
      \autosim@checksubapp#2\@nil
    \else
      \ifx\autosim@t\autosim@subsub
        \autosim@checksubapp#2\@nil
      \else
        \autosim@orig@testreftype#1.#2\\%
      \fi
    \fi
  }%
}
\makeatother

\newcommand{\coderef}[3]{\texttt{\detokenize{#2}},~L#3}
\newcommand{\codelines}[2]{L#2}

\newcommand{\method}{\textsc{AutoSim}}
\newcommand{\na}{\textendash}

\newcommand{\datasetname}[1]{#1}
\newcommand{\dsActiveMatter}{\datasetname{Active matter}}
\newcommand{\dsGrayScott}{\datasetname{Gray-Scott}}
\newcommand{\dsRayleighTaylor}{\datasetname{Rayleigh-Taylor}}
\newcommand{\dsShearFlow}{\datasetname{Shear flow}}
\newcommand{\dsTRL}{\datasetname{Turbulent radiative layer}}
\newcommand{\dsEulerOpenBC}{\datasetname{Multi-quadrant Euler}}
\newcommand{\dsAcousticDisc}{\datasetname{Acoustic discontinuous}}
\newcommand{\dsAcousticInclusions}{\datasetname{Acoustic inclusions}}
\newcommand{\dsAcousticMaze}{\datasetname{Acoustic maze}}

\newcommand{\dsFracDisp}{\datasetname{Fractional dispersion}}
\newcommand{\dsRegTransport}{\datasetname{Regularized transport}}
\newcommand{\dsNonEuclidean}{\datasetname{Non-Euclidean transport}}
\newcommand{\dsCylinderSim}{\datasetname{Cylinder flow}}
\newcommand{\dsCylinderReal}{\datasetname{Cylinder flow observations}}
\newcommand{\dsFoilSim}{\datasetname{Foil flow}}
\newcommand{\dsFoilReal}{\datasetname{Foil flow observations}}
\newcommand{\dsFsiSim}{\datasetname{Fluid-structure interaction}}
\newcommand{\dsFsiReal}{\datasetname{Fluid-structure observations}}
\newcommand{\dsScalarflow}{\datasetname{ScalarFlow}}
\newcommand{\dsDroplets}{\datasetname{Droplets}}

\title{Programmatic Discovery of Physical Dynamics}

\correspondingauthor{Dennis G. Wilson (denniswilson@sakana.ai)}
\paperurl{https://github.com/SakanaAI/AutoSim}

\author[1,2]{Dennis G. Wilson}
\author[1]{Robert Tjarko Lange}
\author[1]{Aravinth Kulanthaivelu}
\author[1]{Stefania Druga}

\affil[1]{Sakana AI}
\affil[2]{ISAE-Supaero}

\begin{document}

\begin{abstract}
Science often advances when theory and measurement disagree.
That theory, as a mathematical model or a computer simulation, has historically been written by hand.
Machine learning can now fit data automatically, but the result is often a black box that predicts without providing a clear, physical explanation.
Here we show that simulation programs can instead be learned from data.
We introduce programmatic regression, the search for complete programs that reproduce data, and \method{}, a system in which coding agents write, execute, and iteratively revise such programs against measurements.
Among the compared learned methods, \method{} achieves the lowest median terminal prediction error on 9 of 20 physical datasets.
A manual audit of three generated solvers identified the physical terms and numerical schemes they implement, showing that programs produced by \method{} can be executed, read, and edited like hand-written simulation software.
In formative interviews, 13 scientists emphasized that trusting such models requires checking physical plausibility alongside accuracy, tracking changes across versions, and testing on independent data.
Together, these results show that programmatic regression opens a direct path from scientific data to automated, testable physical understanding.
\end{abstract}

\maketitle

\begin{figure}[H]
\input{sections/fig-overview}
\end{figure}
\clearpage

\etocdepthtag.toc{mtchapter}
\section{Introduction}

Many physical systems are currently understood through the use of numerical simulations, which domain experts build through the expression of mathematical and physical properties underlying the system.
Simulations established the role of atmospheric CO$_2$ in climate change \cite{manabe1967thermal}, the life cycles of stars \cite{paczynski1970evolution} and the formation of cosmic structure \cite{springel2005simulations}.
Each was compared with observations, and disagreements revealed missing mechanisms or wrong assumptions.
However, understanding sources of error in a simulation program's output compared to data is slow, manual work requiring a high level of specialization in a physics domain as well as computer programming.

Machine learning offers a faster route from data to prediction.
Deep neural networks have been used to forecast weather more accurately than established numerical methods \cite{lam2023graphcast, alet2026operational} and to predict the structures of interacting biomolecules \cite{abramson2024alphafold3}.
However, verifying how such models represent the physical mechanisms underlying the data is difficult \cite{cuomo2022scientific,krenn2022scientific}.
To ensure scientific progress, an understanding of the mechanisms underlying the data is paramount; models must be accurate to be useful, and they must also be open to inspection.

One solution to this has been to build physical structure into the neural network \cite{raissi2019physicsinformed,li2021fno,morel2025disco}.
An alternative family of methods searches for equations that scientists can directly examine, by evolving symbolic expressions \cite{schmidt2009distilling,cranmer2023pysr}, by selecting terms from a library of candidates under physical constraints \cite{brunton2016sindy,rudy2017pdefind}, or by using neural networks and language models to propose them \cite{cranmer2020discovering,shojaee2025llmsr}.
Equations are only one part of a simulation, though, and much of the development cycle of simulation programs focuses on aspects beyond the equations, such as discretization and boundary conditions.

We propose \textit{programmatic regression} as a new form of interpretable machine learning.
Combining program synthesis and symbolic regression, programmatic regression is the search for complete executable programs that match data.
Such a program can represent objects and boundaries, choose a numerical scheme and call existing scientific libraries.
Resulting programs are interpretable in the same way current scientific software is: an expert can read them, execute them, and change them.

Programmatic regression is made possible due to the strong coding capabilities of modern large language models (LLMs) and agents. FunSearch \cite{romeraparedes2024funsearch} and AlphaEvolve \cite{novikov2025alphaevolve} demonstrated that an LLM inside a search loop can improve programs against an automated score, an approach that has been extended to engineering and machine-learning tasks~\cite{lange2025shinkaevolve,liu2024eoh}. Additionally, coding agents can write solvers for equations they are given~\cite{li2025codepde,park2026mcpsim}, analyze scientific data~\cite{li2024boxlm,holt2024hdtwingen}, and choose experiments to identify hidden dynamics~\cite{duan2025scigym,wiemann2026discoverphysics}. LLM-SR and HDTwinGen use language models to propose equations or hybrid models as code fitted to data~\cite{shojaee2025llmsr,holt2024hdtwingen}; programmatic regression extends this search to complete simulation programs. Here, a fixed set of observations guides both the physics and its implementation (\autoref{sec:background}).

We present \method{}, an agentic system that automates the iterative development loop for numerical simulation programs (\autoref{fig:overview}a). Coding agents inspect data, propose a change to a program, execute it, and study where simulation and measurement diverge. An external evaluator executes each program and computes its scores on validation data during search and on test data after search. Every program version and an analysis of it is kept in a branching record, so the search can return to an earlier idea and a human expert can follow the trajectory of how programs were reached. Unlike AlphaEvolve and ShinkaEvolve~\cite{novikov2025alphaevolve,lange2025shinkaevolve}, which keep and revise programs according to their scores, \method{} agents inspect data and simulations, record analyses and choose which program to revise.

We apply \method{} to 20 physical systems to ask three questions of increasing difficulty (\autoref{fig:overview}d).

\noindent \textbf{RQ1}: Can \method{} rebuild simulations that scientists have already written? For these established simulations, the agents receive the dataset descriptions and, where available, solver source, as a scientist reproducing a published simulation would. On all twelve such simulations~\cite{ohana2024thewell,hu2025realpdebench}, \method{} reaches a lower terminal error than the four deep learning methods studied and the lowest of all studied machine learning methods on seven datasets. An expert analysis of three programs generated by \method{} finds familiar physics and numerical methods in new implementations matched to the data.

\noindent \textbf{RQ2}: Can \method{} adapt when the governing equations are new? For use in scientific discovery, \method{} must be able to generate code beyond existing literature. We construct three simulations for this study with their equations withheld, representing familiar but altered physical processes. \method{} achieves the lowest long-range error on one of these systems and the second lowest for the other two.

\noindent \textbf{RQ3}: Finally, can \method{} work from observational data, where only part of the system is measured? On three sets of fluid-dynamics recordings~\cite{hu2025realpdebench}, one of a smoke plume~\cite{eckert2019scalarflow}, and microscope video of self-propelled oil droplets~\cite{liu2024droplets}, \method{} achieves results competitive with deep learning methods. Furthermore, programs generated by \method{} add fitted corrections that standard simulations lack, for example, slowing the flow next to the cylinder to match the measurements (\autoref{fig:cylinder-search}). Effects that appear in the measurements but are missing from a standard model can thus become part of the program.

Because \method{} outputs executable source code whose equations and numerical choices can be inspected, we also conducted formative interviews with 13 domain scientists across nine sessions (\autoref{sec:expert-study}) to identify what evidence researchers require to assess, revise, or reject a generated simulator. These findings guided the design of an interactive viewer for comparing candidate versions, tracing code changes, and mapping model equations to source code. Together, these results show that simulation programs can be learned from data as software that scientists can read, execute, and edit, enabling automated hypothesis testing against physical observations.

\section{Background}
\label{sec:background}

Programmatic regression sits at the intersection of two lines of research: learning models of physical dynamics from data, and searching over executable computer programs.
Existing scientific machine learning methods typically either search for closed-form equations or fit parameters inside a fixed neural architecture.
Program search and coding agents can construct complete software, though most systems assume a known specification or optimize a single scalar score.
This section reviews both areas to situate \method{}.

\subsection{Learning physical dynamics and automatic discovery}
\label{sec:methods-related-systems}

\paragraph{Equation discovery and symbolic regression.}
Early discovery systems such as BACON~\cite{langley1987scientific} derived empirical laws directly from measurement tables.
Symbolic regression extended this goal by evolving mathematical expressions to fit data, recovering Hamiltonians, Lagrangians, and conservation laws from mechanical trajectories~\cite{schmidt2009distilling}; PySR~\cite{cranmer2023pysr} implements this approach as a multi-population evolutionary search, and SymTorch~\cite{tan2026symtorch} distills learned neural updates into symbolic form.
Other equation discovery methods use neural-guided recursive simplification in AI Feynman~\cite{udrescu2020ai} or probabilistic grammars over expression trees~\cite{brence2021probabilistic}.
Sparse regression methods select active terms from a candidate library in SINDy~\cite{brunton2016sindy} for ordinary differential equations and PDE-FIND~\cite{rudy2017pdefind} for partial differential equations, while inductive process modeling~\cite{bridewell2008inductive} assembles dynamical models from a library of process equations fitted to time series.
Language models have recently been used to propose equations or hybrid models as short code fragments in LLM-SR~\cite{shojaee2025llmsr}, evaluated on transformed and synthetic problems in LLM-SRBench~\cite{shojaee2025llmsrbench}, and in HDTwinGen~\cite{holt2024hdtwingen}.
Agent-based extensions couple LLM-proposed physical hypotheses with differentiable simulators for parameter fitting~\cite{ma2024sga}, or call physics tools to infer symmetries that constrain symbolic search~\cite{yang2026kepleragent}.
Across these methods, the learned object is an expression or set of equations, while the state representation, boundary treatment, and numerical integration scheme remain fixed by the user or an external solver.
Programmatic regression searches those implementation choices together with the governing dynamics, scoring the complete simulation program by its autoregressive rollout.

\paragraph{Learned surrogates and hybrid solvers.}
Data-driven surrogate models learn mappings between physical states directly from trajectory data.
Prominent architectures include neural operators such as the Fourier neural operator~\cite{li2021fno}, convolutional networks such as the U-Net~\cite{ronneberger2015unet}, and graph networks for particles~\cite{sanchezgonzalez2020gns} and meshes~\cite{pfaff2021meshgraphnets}.
Recent work scales these predictors to multi-PDE foundation models such as Poseidon~\cite{herde2024poseidon} and targets long-horizon stability through iterative refinement in PDE-Refiner~\cite{lippe2023pderefiner}.
Hybrid methods embed learned components inside numerical solvers, as in machine-learned fluid solvers~\cite{kochkov2021ml}, NeuralGCM for weather and climate~\cite{kochkov2024neuralgcm}, and universal differential equations~\cite{rackauckas2020ude}; DISCO~\cite{morel2025disco} infers an evolution operator from data and advances it numerically.
These approaches fit continuous parameters within a fixed neural or hybrid architecture, yielding strong predictive accuracy while leaving the learned dynamics opaque or bound to a predetermined numerical scaffold.

\paragraph{Coding agents and AI scientists.}
Tool-using coding agents such as SWE-agent~\cite{yang2024sweagent} iterate over reasoning, code execution, and observation following the ReAct pattern~\cite{yao2023react}.
In scientific computing, coding agents generate numerical solvers from given governing equations in CodePDE~\cite{li2025codepde} and AutoNumerics~\cite{du2026autonumerics}, or build physics simulations from natural-language descriptions with simulator feedback in MCPSim~\cite{park2026mcpsim} and JutulGPT~\cite{lie2026jutulgpt}.
Interactive discovery benchmarks such as SciGym~\cite{duan2025scigym}, NewtonBench~\cite{zheng2026newtonbench}, and DiscoverPhysics~\cite{wiemann2026discoverphysics} evaluate whether agents can choose experiments to identify hidden laws.
At a broader scope, end-to-end systems such as The AI Scientist~\cite{lu2026aiscientist} automate research from ideation through manuscript writing, and Co-Scientist~\cite{gottweis2026coscientist} generates and ranks scientific hypotheses for human testing.
\method{} uses coding agents in a focused setting: given a fixed set of observed trajectories, the search constructs an executable simulation program whose quality is assessed on designated evaluation windows (\autoref{sec:scoring-windows}; \autoref{app:dataset-details}).

\subsection{Program search and open-ended exploration}
\label{sec:background-evolution}

\paragraph{Program synthesis and genetic programming.}
Learning executable code from examples has long been studied in program synthesis and evolutionary computation.
Neural program synthesis methods such as DeepCoder~\cite{balog2017deepcoder} and RobustFill~\cite{devlin2017robustfill} induce short programs in domain-specific languages from input--output pairs.
Genetic programming~\cite{koza1994genetic} evolves populations of computer programs through mutation, recombination, and fitness-based selection, and genetic improvement~\cite{petke2018gisurvey} applies similar search operators to modify existing software.
Classical genetic programming relies on syntactic mutation operators that struggle to make coordinated structural changes in general-purpose programming languages.

\paragraph{Language models in evolutionary program search.}
Large language models trained on code address this limitation by acting as semantic variation operators, as demonstrated in Evolution through Large Models~\cite{lehman2022elm} and subsequent LLM-driven genetic programming systems~\cite{hemberg2024evolving}.
FunSearch~\cite{romeraparedes2024funsearch} pairs a pretrained language model with an automated evaluator to discover new cap-set constructions and bin-packing heuristics.
AlphaEvolve~\cite{novikov2025alphaevolve} extends this paradigm to a pipeline of models guided by automated evaluators, finding faster algorithms for complex matrix multiplication, and ShinkaEvolve~\cite{lange2025shinkaevolve} improves the sample efficiency of this evolutionary loop.
Related systems evolve optimization heuristics in EoH~\cite{liu2024eoh}, neural architectures in EvoPrompting~\cite{chen2023evoprompting}, and reward functions in Eureka~\cite{ma2024eureka}.
Tree search over code has similarly been applied to machine-learning engineering in AIDE~\cite{jiang2025aide} and to writing empirical scientific software~\cite{aygun2026empiricalsoftware}.
In these systems, scalar scores rank candidates and determine which programs survive and reproduce.
When rollout error against data serves as that objective, evolutionary program search can perform programmatic regression directly; we evaluate ShinkaEvolve in this role as a baseline (\autoref{sec:methods}).

\paragraph{Open-ended exploration for deceptive search.}
Optimizing a single objective can be deceptive: intermediate stepping stones needed to reach a strong solution often score poorly, causing greedy or fitness-ranked selection to discard them~\cite{lehman2011abandoning}.
Quality-diversity algorithms such as MAP-Elites~\cite{mouret2015mapelites,cully2015robots} address deception by preserving high-performing solutions across behavioral niches, while minimal-criterion open-ended evolution~\cite{soros2014openended} admits any candidate that satisfies a basic viability requirement and keeps all valid lineages available for further variation.
Constructing a simulation program from data is prone to such deception, because introducing a new state representation, boundary condition, or numerical scheme can initially worsen prediction error before subsequent refinements make it effective.
\method{} therefore pairs a minimal-criterion archive of valid programs with agent-guided parent selection, allowing coding agents to inspect code, error diagnostics, and prior analyses when deciding which program to revise next (\autoref{sec:search-procedure}).

\section{Method}
\label{sec:methods}
\label{sec:autosim-framework}

\method{} implements programmatic regression by searching for executable numerical models whose simulated dynamics agree with observed trajectories (\autoref{fig:overview}a).
At each iteration, coding agents select an existing program, modify its source, and analyze the resulting simulation.
Program modifications can change both the proposed physical mechanism and its numerical implementation, including the equations, state representation, boundary treatment, and numerical solver; the only constraint is defining an executable rollout function for evaluation on designated scoring windows. Some scoring windows share trajectories or frames with search data (\autoref{sec:scoring-windows}; \autoref{app:dataset-details}).
The mathematical model and the procedure used to simulate it therefore develop together, and the search remains open-ended as code can continue to complexify to improve data agreement.

\begin{figure*}[t]
\centering
\includegraphics[width=\textwidth]{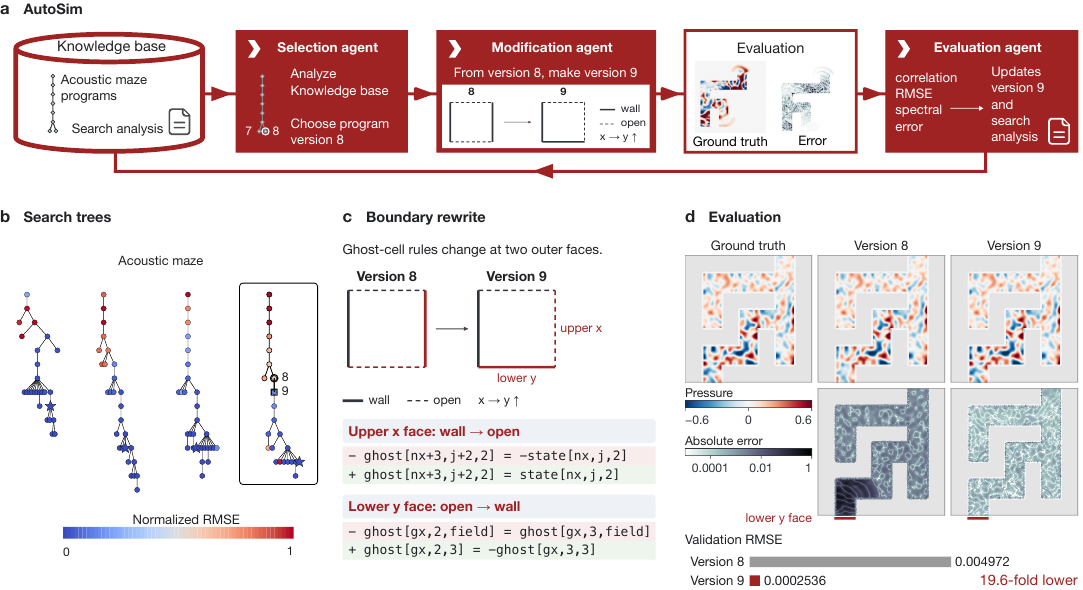}
\caption{\textbf{A boundary revision in the \dsAcousticMaze{} search.} \textbf{a},~One selection, modification and evaluation cycle. \textbf{b},~Four search trees; the framed tree is the search examined in \textbf{c} and \textbf{d}. \textbf{c},~Version 9 revised the outer boundary and ghost-cell rules. \textbf{d},~Ground truth, parent (v8) and child (v9) pressure fields, colored relative to the symmetric display limit, at the final frame of the same 32-frame validation rollout, initial condition 0, with absolute errors on a shared logarithmic scale. Validation RMSE fell from 0.004972 to 0.0002536 between these versions. This comparison measures the combined revision.}
\label{fig:method-overview}
\end{figure*}

The agents have access to tools for inspecting the data and comparing predictions with observations, and to a knowledge base that retains programs, measurements, and analyses from earlier iterations.
This record allows a search to branch from an earlier model and revisit an idea in light of subsequent evidence.
Measurements are computed outside the candidate program, so a proposed model is assessed through its executed behavior.
The resulting program tree makes the sequence of revisions available for inspection alongside the final model (\autoref{fig:method-overview}a,b).
The search procedure is described in \autoref{sec:search-procedure}, the knowledge base and its tools in \autoref{sec:knowledge-base}, and both in more detail in \autoref{app:autosim}.

\subsection{Search procedure}
\label{sec:search-procedure}

Each search builds a tree of candidate programs for a target dataset.
The agent writes the first candidate from the available observations, dataset description, and reference material; the tree initially contains no valid simulation programs.
Subsequent iterations use separate agent calls to select a parent, modify its code and analyze the outcome.
The selection call reviews the program tree and accumulated analyses, updates a summary of the work so far, and chooses a candidate program to develop.
Earlier candidates remain available as starting points for modification, allowing the search to revisit a model or pursue an alternative numerical formulation.
The modification call inspects that candidate and proposes a new program, which \method{} executes and measures.
If the program is executable, it enters the program tree.
Non-executable programs and their diagnostics are also described in the knowledge base.
Measurements of data comparison are then used in the final agentic call per iteration, which interprets the measurements and records an analysis for later iterations.
\autoref{fig:method-overview} illustrates this cycle.
\autoref{app:impl-ablations} relates this design to open-ended search and gives the search configuration.
\autoref{app:autosim-ablations} compares this configuration with reduced variants and alternative coding agents and languages.

\subsection{Knowledge base and scientific context}
\label{sec:knowledge-base}

The knowledge base of \method{} is a structured memory of the search, as well as a storage structure for information about the dataset, updated throughout the search process.
The knowledge base stores programs, their parent relationships, numerical measurements and agent-written analyses in an SQLite database.
Measurements, such as RMSE and correlation, and analysis text of the program and its evaluation are recorded in separate fields of the knowledge base, so an agent's explanation can be checked against the output of the evaluator.
The knowledge base also retains dataset summaries and fitting procedures associated with generated programs.
Throughout the search, earlier program versions, their evaluation metrics, and analyses about their contribution to the search remain inspectable for agents.
The knowledge base is designed both for the agentic steps of \method{} and for human experts to analyze post hoc in order to gain insight from differences between program versions and their evaluations.
Agents read the knowledge base and compare simulations with observations through a suite of command-line tools (\autoref{app:autosim-tools}).

For the established simulations and the observational recordings, agents receive the information that a scientist modeling a published dataset would have.
The knowledge base is initialized with a description of each dataset and, where one is available, the source code of a generating or related solver, and agents have web access.
No solver is available for \dsDroplets{}; its knowledge base holds the dataset description, which describes the recording and states no mechanism for the droplet motion.
These benchmarks and their solvers are public and are likely part of the training data of current language models, so withholding this information would not remove prior knowledge of them (\autoref{app:dataset-details}).
The three constructed systems (evaluated in \autoref{sec:learning-unseen-physics}; equations in \autoref{app:noncanonical-datasets}) serve as the control for prior knowledge: their equations and generators were written for this study and were not supplied to the agents.
For the observational recordings, no program generated the measurements, so the effects that a simulation of the experiment omits must be learned from the recordings.

\subsection{Program and \method{} evaluation}
\label{sec:scoring-windows}

Programs generated during search are evaluated by their comparison to data using an evaluation component of \method{}.
A candidate program defines a function $r$ which receives an initial observation window, associated metadata $m$, a time interval $\Delta t$ and a requested rollout length $T$:
\begin{equation}
  r(x_{0:k-1},m,\Delta t,T) \longrightarrow \hat{x}_{k:k+T-1}.
  \label{eq:program-regression-interface}
\end{equation}
The window holds $k$ frames, six or four depending on the dataset and 32 on \dsDroplets{} (\autoref{app:dataset-details}).
The metadata include permitted scalar parameters; static spatial fields can also be supplied when enabled for the dataset and the search.
This rollout function is the only requirement for the programs generated by \method{}: $r$ must be properly defined and executable.
Other than $r$, the candidate program can determine the time integration, may call available scientific libraries, and can define any other functions or program structures.
In the reported experiments, generated programs are written in Julia (\autoref{app:abl-language} compares Python).
After initialization, a simulation program advances using its own predicted state, without access to the future observations against which it is scored.
An optional \texttt{fit(train)} procedure allows the program to estimate parameters from the training examples supplied by the evaluator.
The system assigns data to training, validation and test roles and withholds the scoring targets from the simulation process.

The evaluator executes the candidate in an independent process, supplies its inputs and compares the returned fields with reference trajectories.
This separation addresses reward hacking: studies of language-model agents have documented attempts to improve measured performance by modifying tests or reward mechanisms \cite{gabor2025evilgenie,denison2024rewardtampering}.
The simulation process operates with a read-only file system, without network access and under time limits.
Scores and diagnostics are computed outside the candidate program and returned to the search, and the reported test scores were computed after search with a pinned evaluator revision.
The search agent could inspect validation windows. The sandbox also left files from other runs readable, so strict cross-run test isolation was not guaranteed.

\paragraph{Baselines and controls.}

We compare \method{} against multiple approaches for learning dynamics from observations.
A U-Net~\cite{ronneberger2015unet}, a ConvNeXt U-Net~\cite{liu2022convnext} (abbreviated as CNext U-Net in figures), and a Fourier Neural Operator (FNO)~\cite{li2021fno} learn field-to-field prediction maps.
DISCO~\cite{morel2025disco} infers the parameters of a dynamical model and advances that model numerically.
PySR~\cite{cranmer2023pysr} searches directly for symbolic update expressions, while SymTorch~\cite{tan2026symtorch} distills a learned neural update into expressions.
ShinkaEvolve~\cite{lange2025shinkaevolve} provides a second search over executable programs, using language-model proposals and error-based selection; although developed as a general program search method, it is used here for programmatic regression with rollout RMSE as its objective.
For \method{}, the reported program is chosen based on validation RMSE after a dynamics check and a source-code check (\autoref{app:impl-ablations}).
All methods predict successive states without receiving future observations and are scored with the same rollout evaluation procedure.
Persistence, which repeats the last observed frame, measures how much agreement can be achieved without modeling change.

Methods are compared using vRMSE and correlation duration (\autoref{tab:compact-all-1} through \autoref{tab:compact-all-3}).
vRMSE expresses the prediction error at step $t$ relative to the spatial variation of each reference field, allowing fields with different physical units to contribute comparably:
\begin{equation}
  \mathrm{vRMSE}(t) = \frac{1}{NF}\sum_{n=1}^{N}\sum_{f=1}^{F}\sqrt{\frac{\langle(\hat{x}_{n,f,t}-x_{n,f,t})^{2}\rangle}{\operatorname{Var}(x_{n,f,t})+\epsilon}},
  \label{eq:vrmse}
\end{equation}
where $\langle\cdot\rangle$ and $\operatorname{Var}$ are taken over spatial cells, the sums range over the $N$ test windows and $F$ fields, and $\epsilon=10^{-7}$.
Correlation duration is the fraction of the requested rollout for which spatial Pearson correlation remains at or above $0.8$ from the first predicted step.
An interrupted or incomplete prediction has a duration of zero.
Training budgets, input representations and model-selection procedures differ between methods; \autoref{app:baseline-details} specifies these configurations.
The \method{} software is available at \url{https://github.com/SakanaAI/AutoSim}.

\paragraph{Datasets and data access.}

We evaluate \method{} on 20 datasets in three groups: twelve established simulations (nine from The Well~\cite{ohana2024thewell} and three from RealPDEBench~\cite{hu2025realpdebench}), three constructed systems with unfamiliar governing equations (\autoref{app:noncanonical-datasets}), and five observational datasets (three RealPDEBench recordings~\cite{hu2025realpdebench}, \dsScalarflow{}~\cite{eckert2019scalarflow}, and microscope video of active oil droplets, \dsDroplets{}~\cite{liu2024dropletdata,liu2024droplets}).
Data access follows each method's training and search procedure.
Neural and symbolic baselines are trained on their configured training datasets, and the neural baselines use validation samples for checkpoints and early stopping. \method{} can use training samples for the optional \texttt{fit} procedure and evaluates candidates using validation samples.
Comparison scores use designated test windows evaluated after search.
For The Well and the constructed systems, training, validation and final scoring windows came from the source validation partition. Some shared trajectories and frames. On the three simulated RealPDEBench flow datasets, the search also received pressure, and on two it received obstacle masks, while the baselines trained on velocity. On \dsDroplets{}, the training, validation and test windows come from disjoint movies.
\autoref{app:dataset-details} specifies the sampling, trajectory separation and contextual fields for each dataset family.
\autoref{app:statistics} describes how the repetitions of each method are aggregated and which analyses use statistical tests.

\section{Results}
\label{sec:results}
We compare \method{} with the baselines of \autoref{sec:methods} by autoregressive rollout across the twelve established simulations (\autoref{sec:learning-simulations}), the three constructed systems (\autoref{sec:learning-unseen-physics}), and the five observational datasets (\autoref{sec:learning-real-data}); \autoref{sec:expert-study} reports interviews with domain scientists.
The full quantitative comparison across all 20 datasets and eight methods is given in \autoref{tab:compact-all-1} through \autoref{tab:compact-all-3} (\autoref{app:supplementary-results}).

\subsection{Reconstructing established simulations}
\label{sec:learning-simulations}

We first examine whether \method{} can reconstruct processes for which established numerical models are available.
The evaluation comprises nine simulation datasets from The Well \cite{ohana2024thewell} and three simulation datasets from RealPDEBench \cite{hu2025realpdebench}, spanning wave propagation, reaction--diffusion, and fluid motion. These systems require a model to describe interactions across space as well as changes through time.

\begin{figure*}[tbp]
\centering
\includegraphics[width=\textwidth]{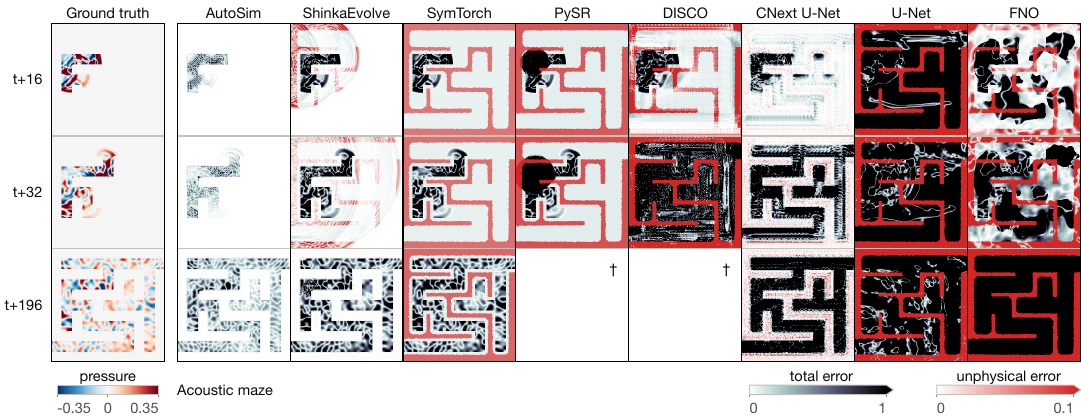}
\caption{\textbf{Long-horizon rollouts on the \dsAcousticMaze{} dataset.}
Data and error from autoregressive rollout; $\dagger$~marks rollouts terminated due to divergence or errors. In \dsAcousticMaze{}, acoustic waves propagate through and are bound in a maze; waves that fall outside of the maze are unphysical and are highlighted in red. Representing the maze is an example of the logic often encoded by hand in simulations; automatic methods must learn to represent the maze in addition to the acoustics physics.}
\label{fig:maze}
\end{figure*}

For example, in \dsAcousticMaze{}, acoustic waves propagate and reflect within the boundaries of a simulated maze.
Given that \method{} models physical processes through executable programs, the representation of objects and boundary conditions is simpler than in many machine learning pipelines.
This is illustrated in \autoref{fig:maze},
where the generated program preserves the confinement of acoustic waves inside the maze, while several competing predictions spread into the walls or lose the wave pattern. The inclusion of such limitations in numerical or machine learning models is currently a manual process, which is difficult for real-world tasks. \method{} can perform this step automatically.

A domain expert manually audited three established-simulation solvers from separate GPT-5.6-sol searches (\autoref{app:physics-validation}). The audit identifies physical terms and numerical schemes in those programs. The benchmark tables report the main Fugu-ultra \cite{tang2026sakana} searches.
The \dsAcousticDisc{} program computes exchanges between neighboring cells using the local material properties and distinguishes reflecting from open boundaries.
The \dsEulerOpenBC{} program evolves conserved fluid quantities using numerical fluxes designed to handle discontinuities.
The \dsShearFlow{} program couples an incompressible-flow solver to the transport and diffusion of a passive tracer.
In each case, the source exposes both the physical model and the numerical choices needed to execute it.
These examples show how programmatic regression can produce simulations whose construction can be examined using the same concepts as manually developed scientific software.

\begin{figure*}[p]
\centering
\includegraphics[width=\textwidth]{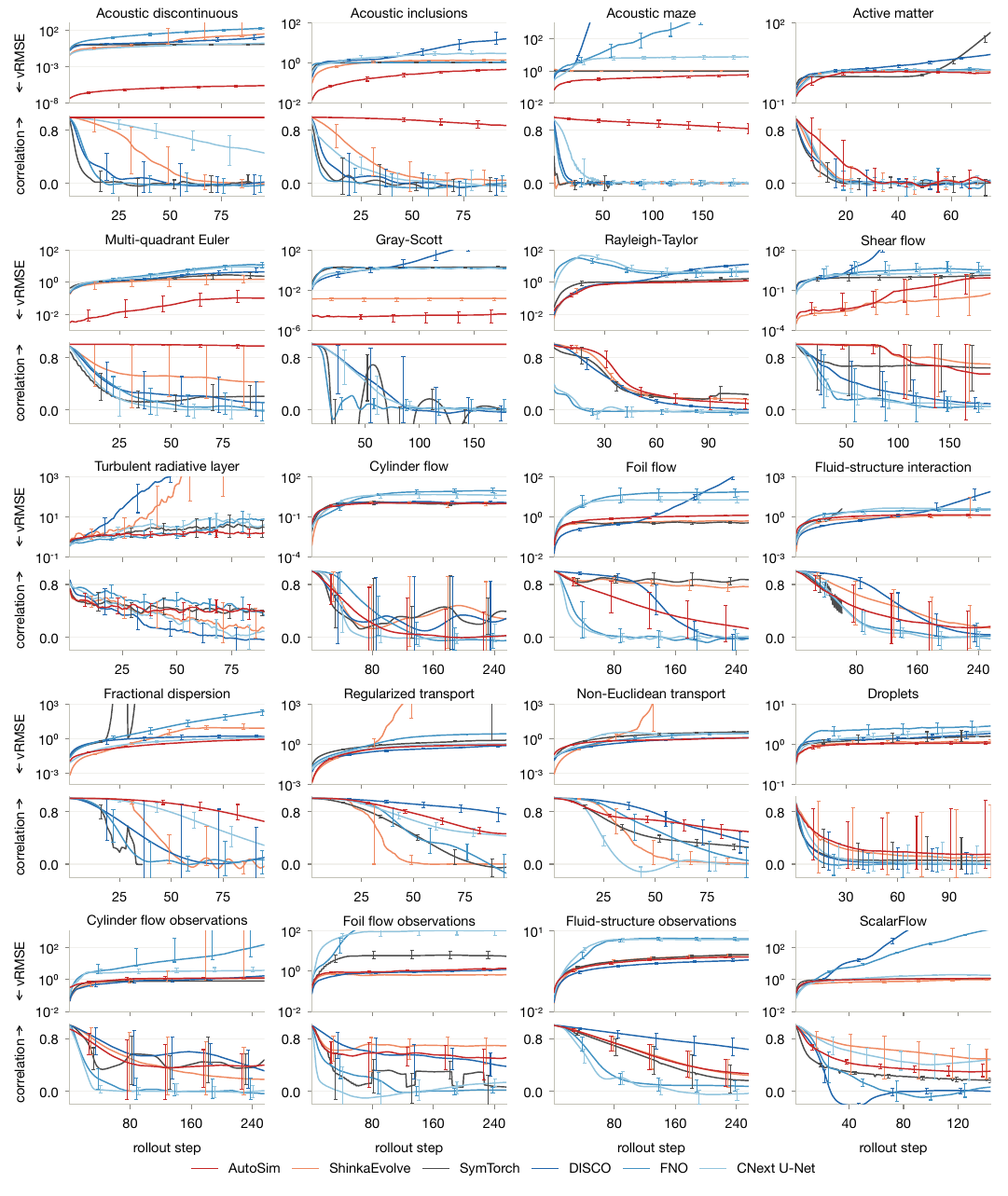}
\caption{\textbf{Autoregressive rollout error and correlation across all 20 datasets.} Six methods are shown (PySR and U-Net omitted) across 12 established simulations (rows 1--3), 3 constructed systems and \dsDroplets{} (row 4), and 4 other observational datasets (row 5). Each panel plots median vRMSE (IQR bars) above mean correlation (min--max bars) across test initial conditions for one run per method (all runs pooled on \dsEulerOpenBC{}, \dsRayleighTaylor{}, and \dsDroplets{}). Axes vary by panel, curves exiting the top diverged, and arrows indicate better values. Fitting targets used full horizons here, against 32 steps in \autoref{tab:compact-all-1} through \autoref{tab:compact-all-3} (16 steps for both on \dsDroplets{}).}
\label{fig:all-rmse-a}
\end{figure*}

We further validate the physical realism of programs generated with \method{} via long-horizon autoregressive rollout in \autoref{fig:overview}c and \autoref{fig:all-rmse-a}, measuring both error and correlation.
\method{} achieves the lowest reported median terminal-horizon vRMSE among the compared learned methods on seven of the twelve established simulation datasets (\autoref{tab:compact-all-1} and \autoref{tab:compact-all-2}).
On all twelve, its median terminal vRMSE is lower than that of each of the four neural methods.
On the \dsAcousticDisc{} dataset, shown in \autoref{fig:overview}b,c, for which the knowledge base contains the generator released with the dataset, \method{} reconstructs the simulation with vRMSE below $3\times10^{-6}$ over the full horizon.
On \dsAcousticMaze{} (\autoref{fig:all-rmse-a}) and \dsEulerOpenBC{} (\autoref{fig:overview}c), \method{} maintains a strong correlation with the reference over the displayed horizon, while the other methods lose agreement much earlier.
On \dsGrayScott{}, both \method{} and ShinkaEvolve sustain the evolving reaction--diffusion patterns.
Interpretable forms of regression, either programmatic or symbolic, achieve the lowest error on long-horizon prediction across the studied methods for these 12 datasets.
Interpretability does not need to come at the cost of predictive performance.

\method{} can therefore reconstruct established simulations across a variety of domains, resulting in code that is directly inspectable by experts.
Because these twelve datasets were generated by code, the agents received the information a scientist reproducing a published simulation would have (\autoref{sec:knowledge-base}, \autoref{app:dataset-details}).
Simulation reconstruction remains non-trivial: the supplied information is usually incomplete and the generated simulations use Julia, a language that none of the source generators use.

\subsection{Discovering non-canonical physical dynamics}
\label{sec:learning-unseen-physics}

Reconstructing a familiar process leaves open whether \method{} can discover physical relationships that are present only in the data, outside the information available through context or language-model training.
Inspired by DiscoverPhysics \cite{wiemann2026discoverphysics}, we examine this question using three systems constructed for this study, with their generating equations and source programs withheld from \method{}.
Each changes a familiar physical operation.
In \dsFracDisp{}, the damping and propagation of spatial patterns depend on their wavelength through a hidden fractional power.
In \dsRegTransport{}, transport amplifies broad structures while suppressing small-scale fluctuations.
In \dsNonEuclidean{}, transport follows a geometry that ordinary anisotropic diffusion cannot represent.
The equations describing these non-canonical systems are given in \autoref{app:noncanonical-datasets}.

Across the three non-canonical datasets, \method{} has the lowest terminal error and longest correlation duration on \dsFracDisp{}. DISCO leads on these measures for \dsRegTransport{} and \dsNonEuclidean{}, with \method{} ranking second and third by correlation duration, respectively, and second on both by terminal vRMSE (\autoref{tab:compact-all-3}).
The selected programs show how much of each hidden law the searches recovered (\autoref{app:noncanonical-programs}).
On \dsFracDisp{}, all four programs contain the growth and cubic terms of the generating equation, and one reproduces its wavelength dependence over the range of growing patterns with a fitted rational operator. On \dsRegTransport{}, two of four contain its amplifying and smoothing transport terms at reduced strength, and on \dsNonEuclidean{} no program represents the non-Euclidean transport geometry.
This demonstrates that coding agents will tend towards the distribution of existing information, either from LLM training or context given through web search and other tools.
However, as seen in \dsFracDisp{}, data-driven search can push coding agents away from known information and towards alignment with data.

\subsection{Discovery from partial observation}
\label{sec:learning-real-data}

For utility in scientific discovery, programmatic regression should be able to create simulation programs from physical observations, where the measured fields may provide only a partial description of the underlying system.
To examine this, we use RealPDEBench's recordings of cylinder flow, flow around an airfoil, and fluid--structure interaction \cite{hu2025realpdebench}, smoke plume observations from \dsScalarflow{} \cite{eckert2019scalarflow}, and microscope video of two species of self-propelled oil droplets, \dsDroplets{} \cite{liu2024droplets,liu2024dropletdata}, in which the fluid and chemical fields that drive the droplets are not recorded.
These data extend the task beyond reproducing the output of existing numerical generators to the imperfect conditions of observational data.

Replicating observational data through numerical simulations is made challenging by observational artifacts and partial observability.
On the RealPDEBench recordings, the neural network method DISCO is the closest to measurements, albeit with the highest inference cost among compared methods (\autoref{app:inference-cost}).
On \dsDroplets{}, ShinkaEvolve has the lowest error up to $t{+}16$ and \method{} at $t{+}32$ and the terminal horizon, while DISCO is third at $t{+}32$ and fifth at the terminal horizon (\autoref{tab:compact-all-3}).
On two of the RealPDEBench observational datasets, however, no method has a lower error than simply repeating the last observed frame, as error rewards static predictions in fluid dynamics problems.
A prediction that slowly comes to rest stays close to the average of a fluid's flow and scores well on error, although it no longer describes anything that moves.
We therefore also compare physical behavior of the solutions, using statistics on flow movement and vortex shedding to understand the realism of compared methods (\autoref{app:rpb-analysis}).
On the RealPDEBench statistics, DISCO and \method{} are not separable; both recreate physical phenomena similar to the original data, while DISCO agrees more closely with the data at the pixel level.
Scientists use simulations to capture how a system behaves, and a single metric does not usually represent that well.
Programmatic regression like \method{} allows for flexible definitions of data agreement while still driving search towards it.

\begin{figure*}[t]
\centering
\includegraphics[width=\textwidth]{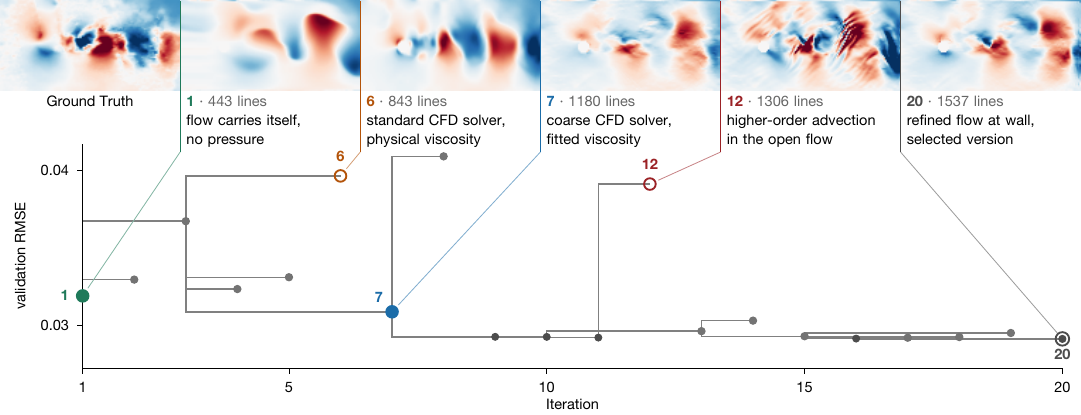}
\caption{\method{} program search on the \dsCylinderReal{} dataset, where a fluid moves around a rigid cylinder. \method{} identifies the correct PDE family by version 3, and uses a coarse version with viscosity parameters fit to the data in version 7. The search also finds program modifications like versions 6 and 12 which are abandoned by later versions. Version 20 adds a fitted mobility term in a thin shell around the cylinder.}
\label{fig:cylinder-search}
\end{figure*}

An example of \method{}'s search is shown in \autoref{fig:cylinder-search}, showing a dataset of flow around a cylinder. The provided simulation of RealPDEBench for this dataset uses a standard computational fluid dynamics (CFD) solver with parameterized viscosity, similar to the program version 6 found by \method{}. However, real data contain effects that are not always accounted for in simulations. The selected version 20 adds a term that the standard incompressible flow model lacks: a mobility correction in a thin shell around the cylinder, fitted to the observed flow near the body. On this dataset, the wakes predicted by \method{} and DISCO are also closer to the observation than RealPDEBench's own simulation of the same experiment (\autoref{fig:rpb-violins}). This agreement leaves open how much of the improvement came from the fitted correction and what physical effect it represents.\ We next ask what evidence researchers would need to judge such a model.

\subsection{Formative interviews with scientists}
\label{sec:expert-study}

We conducted formative semi-structured interviews with 13 scientists across nine feedback sessions to understand what evidence researchers require to assess, steer, or reject a generated simulator. Across physical, environmental, and life-science domains, participants emphasized that convincing evidence depends on whether the goal is prediction or mechanistic explanation. An astrophysics researcher asked what a telescope would observe, requiring simulated states to be translated into observable spectra with uncertainties. A physical oceanographer called for geographic error maps and checks against independent observations instead of reusing fitting inputs, whereas sparse observations in a geospatial setting made baselines uncertain and motivated ablation tests to isolate individual changes. An insect navigation group prioritized behavioral trajectories under a new avoidance condition over visually plausible frames. In contrast, collaborators in an operational setting were willing to act on a useful forecast even when the underlying mechanism remained uncertain.

Direct feedback on demonstrations of \method{} exposed concrete interface friction alongside prospective workflows. Researchers reported being excited after viewing three simulation examples and could read the code diff, but struggled to judge visual differences between candidate program versions and their respective rollouts (cf.\ the matched comparison on an archived run in \autoref{fig:method-overview}d). Open questions centered on whether a run starts from data, a prompt, or both; which model families the search can explore; how independent observations are enforced; and whether small examples scale to larger problems. Among proposed uses, researchers highlighted screening parameter sweeps, testing missing mechanisms in existing solvers, and comparing candidate equations to design follow-up experiments, such as testing turn responses in insect navigation or starting from well-characterized wave-propagation data before modeling cell synchronization onset. Across nearly all sessions, researchers emphasized workflow portability, requesting exportable, runnable code they could audit or discuss with experimental collaborators. They also noted that scrutiny scales with stakes, shifting from loose guidance during exploration to full code and assumption checks before sharing or publishing. Finally, participants stressed a preference for local execution and portable evidence bundles to establish trust in both the simulation programs and the data used.

\autoref{tab:interview-themes} illustrates five cross-cutting themes with 12 representative codes and illustrative quotes attributed by domain. Preferences for exploration history diverged, ranging from revisiting failed or crashed runs for surprising physics, to leading with the selected result, which supports a results-first interface with on-demand history. Guided by this feedback, we iterated on an interactive viewer that compares more than two candidate versions on a single synchronized playback slider, diffs any pair of versions, presents extracted model terms as equations with LaTeX export, and traces each term directly to its lines of code. Because the interviews preceded this viewer, participants have not yet evaluated these interface changes, and the study does not establish usability or productivity gains. \autoref{app:expert-study} documents the interview procedure, six code families, and COREQ reporting, and compares the viewer shown in the interviews with the updated interactive viewer (\autoref{fig:viewer_comparison}).

\begin{table*}[!htbp]
\centering
\caption{\textbf{Illustrative quotes for 12 codes across five themes from the formative expert interviews ($n=13$ experts across nine coded sessions).} Each theme groups representative codes with a concise definition and quotes from scientists. Design implications, the 47-code structured codebook, and the resulting design changes appear in \autoref{app:expert-study}.}\label{tab:interview-themes}
\begingroup
\small
\setlength{\tabcolsep}{3.8pt}
\renewcommand{\arraystretch}{1.16}
\newcommand{\AStheme}[1]{\raisebox{0pt}[0pt][0pt]{\parbox[t]{\linewidth}{\raggedright\bfseries #1}}}
\newcommand{\ASshade}{\cellcolor[rgb]{0.93333,0.95294,0.97647}}
\newcommand{\ASheader}[1]{\multicolumn{1}{c}{\rule[-6.5pt]{0pt}{18.5pt}\color{white}\bfseries #1}}
\newcommand{\ASexcerpt}[2]{\textit{``#1''}\unskip\nobreak\hfill\penalty50\hskip1em\hbox{}\nobreak\hfill\mbox{\footnotesize\textendash~#2}}
\newlength{\ASthemewidth}\settowidth{\ASthemewidth}{\bfseries reconstruction}
\newlength{\AScodewidth}\settowidth{\AScodewidth}{Mechanistic}

\begin{tabularx}{\linewidth}{
  >{\raggedright\arraybackslash}p{\ASthemewidth}
  >{\raggedright\arraybackslash}p{\AScodewidth}
  >{\raggedright\arraybackslash}p{.21\linewidth}
  >{\raggedright\arraybackslash\rightskip=0pt plus 2em\relax}X}
\rowcolor[rgb]{0.62353,0.13725,0.13725}
\ASheader{Theme} &
\ASheader{Code} &
\ASheader{Definition} &
\ASheader{Illustrative quote} \\

\AStheme{Separate mechanism from fit}
 & \ASshade Mechanistic plausibility
 & \ASshade Does the equation make scientific sense?
 & \ASshade \ASexcerpt{It would be great if we can have a metric for the equation itself.}{Systems biology researcher} \\
 & Model explanation
 & Link the code to familiar equations.
 & \ASexcerpt{I can understand that equation, maybe not the code.}{Statistical physics researcher} \\

\midrule[0.25pt]
\AStheme{Explain scientific changes}
 & \ASshade Change attribution
 & \ASshade Find the change in the code.
 & \ASshade \ASexcerpt{You click on that bullet point and then it opens up the code diff.}{Geospatial AI researcher} \\
 & Code readability
 & Gauge how much code a reviewer can read.
 & \ASexcerpt{Hundreds of lines of code are not very digestible for most people, right?}{Geospatial AI researcher} \\

\midrule[0.25pt]
\AStheme{Support independent reconstruction}
 & \ASshade Held-out tests
 & \ASshade Test on data excluded from fitting and selection.
 & \ASshade \ASexcerpt{You need independent data. You can't validate it based on the same input data that you use.}{Physical oceanography researcher} \\
 & Researcher verification
 & Check a result independently.
 & \ASexcerpt{Whenever there is a part of the paper that depends on it, I check the code.}{Operations researcher} \\
 & \ASshade Reference data
 & \ASshade Choose observations for comparison.
 & \ASshade \ASexcerpt{How does this compare to what we're able to get out of observations?}{Astrophysics researcher} \\

\midrule[0.25pt]
\AStheme{Make steering and history optional}
 & Run guidance
 & Set when a run should pause for input.
 & \ASexcerpt{Try this combination of parameters \ldots{} until you've got an answer that is either exactly what we're looking for or falls within these bounds, at which point check back in.}{Astrophysics researcher} \\
 & \ASshade Failed runs
 & \ASshade Revisit unsuccessful versions.
 & \ASshade \ASexcerpt{I would want a way to go back, sort of at leisure, and look at the failures.}{Astrophysics researcher} \\
 & Level of abstraction
 & Choose the model's level of detail.
 & \ASexcerpt{Sometimes, we are not really sure what level of abstraction is best.}{Insect navigation researcher} \\

\midrule[0.25pt]
\AStheme{Automate sweeps, retain scientific judgment}
 & \ASshade Division of labor
 & \ASshade Decide who sets the question.
 & \ASshade \ASexcerpt{The judgment part of it is the missing part for me.}{Operations researcher} \\
 & Use case
 & Map a simulation to an observable.
 & \ASexcerpt{If I pointed a telescope at the thing that you've simulated, what would I see?}{Astrophysics researcher} \\
\end{tabularx}
\endgroup
\end{table*}

\section{Discussion}
\label{sec:discussion}

Programmatic regression changes how data-driven models of physical dynamics are built: coding agents search directly for executable simulation programs that agree with observations.
Both our benchmark results and our interviews with scientists validate this approach as a practical opportunity for computational science.
Across 20 physical systems, \method{} achieves long-horizon accuracy competitive with physics-based deep learning while producing readable numerical solvers (\autoref{app:physics-validation}).
In formative interviews across domains (\autoref{sec:expert-study}, \autoref{tab:interview-themes}), scientists saw clear uses for automated model search and specified the evidence needed to trust generated code.

The primary impact of programmatic regression lies in how scientists build and revise numerical models.
Developing a simulator manually requires repeated cycles of formulating equations, choosing numerical schemes and boundary rules, debugging solver code, and diagnosing errors against data.
With \method{}, scientists can point coding agents at observational measurements (with domain context, hypotheses, or an existing solver), let automated search write and evaluate candidate implementations, and inspect the resulting code and rollouts.
Routine implementation and sweeps shift to agents, while problem framing, model scope, and physical judgment stay with the researcher (\autoref{tab:interview-themes}).
Retaining every candidate, metric, and analysis in a structured knowledge base turns development into an auditable record, leading with the selected solver while keeping diffs and failed branches inspectable on demand \cite{kery2018interactions}.
Because \method{} is modular across coding agents (\autoref{app:abl-agent}), advances in code generation carry over directly to model discovery.

Programmatic regression also has direct implications for explainability in physics-based deep learning.
Much work seeks to explain trained neural surrogates post hoc or distill them into symbolic expressions \cite{cranmer2020discovering,krenn2022scientific,tan2026symtorch}.
As argued in high-stakes machine learning more broadly \cite{rudin2019stop}, explaining a black-box predictor after training is less direct than learning an inherently interpretable model from the start.
Generating numerical simulation programs offers that alternative for physical systems: the learned model is already expressed as explicit equations, boundary conditions, discretizations, and time integrators in standard source code (\autoref{app:physics-validation}) that scientists can inspect, edit, and run inside existing workflows.
Acceptable evidence depends on whether a model serves prediction or mechanistic explanation \cite{shmueli2010explain}; executable code supports both, from empirical corrections fitted to partial data (such as the near-cylinder shell in \autoref{fig:cylinder-search}) to full physical verification.

Several boundaries of this study point to concrete next steps.
First, our strongest benchmark gains come from established simulations where descriptions and reference code were available; on withheld non-canonical equations, searches leaned toward familiar formulations.
This reflects known limits of current language models in proposing unfamiliar explanatory premises \cite{zahavy2026jump} and motivates search strategies that preserve diverse or novel hypotheses \cite{lehman2011abandoning}.
Second, our observational evaluation covers five datasets with differing data access and compute budgets; real deployments require stricter data independence \cite{kapoor2023leakage} than our shared-trajectory windows and cross-run sandbox visibility (\autoref{sec:scoring-windows}, \autoref{app:experimental-details}), alongside comparisons with newer diffusion and wavelet neural operators \cite{yoo2026diffusionrollout,hu2025wavelet} and hybrid programs pairing explicit solvers with learned closures \cite{reichstein2019deep}.
Third, the interviews motivate follow-up studies comparing the original interface and the interactive viewer (\autoref{app:expert-study}, \autoref{fig:viewer_comparison}), and testing whether a lab can gain insights using \method{} on fresh observations.

Our results show that learning physical dynamics from data does not require trading interpretability for predictive accuracy.
By turning numerical modeling into an automated, inspectable search grounded in data, programmatic regression brings machine learning into the executable practices of science and expands how researchers test physical hypotheses.

\clearpage

\section*{Acknowledgements}

We would like to thank many colleagues from Sakana and beyond: Artem Shmatko for his help with the SIMBIOCHEM workshop paper; Luca Grillotti and Sebastian Risi for feedback on the article and figures; Ryuichi Maruyama and the design team for their guidance on the communication and design aspects of \method{}; Yujin Tang for his generosity in our use of Fugu; and Llion Jones and David Ha for their support and advice. We also thank all of the experts interviewed, some of whom extend thanks to the EPIC Assembly project, for their time and insights into the diverse ways that people do science.

\bibliographystyle{plainnat}
\bibliography{references}

\clearpage
\appendix
\etocdepthtag.toc{mtappendix}
\etocsettagdepth{mtchapter}{none}
\etocsettagdepth{mtappendix}{subsection}
\etocsettocstyle{\section*{Appendix contents}}{}
{\setlength{\parskip}{0pt}\tableofcontents}
\clearpage

\section{\method{} method details}
\label{app:autosim}

A high-level description of \method{} is given in \autoref{sec:autosim-framework}.
This appendix details the search configuration, the command-line tools for inspecting the knowledge base, the database schema, program size during search, search and inference costs, and statistical procedures.

\subsection{\method{} search details}
\label{app:impl-ablations}

The \method{} experiments share a core search configuration across the 20 datasets.
Each search begins with an empty program archive and a budget of 30 iterations.
The first iteration writes an initial program; later iterations select a parent, modify its source, and analyze the measured outcome (\autoref{sec:search-procedure}).
Drawing on minimal-criterion open-ended evolution (\autoref{sec:background-evolution}), a candidate enters the archive whenever it defines the required interface and executes without error; its error need not improve on that of its parent.
There is no cap on model structure beyond a maximum source length per candidate, and programs grow rapidly in lines of code and function definitions early in search (\autoref{fig:code-complexity}).
Because agents choose where to branch in the program tree using error metrics, prior analyses, and source code, the agents act as the search heuristic and produce diverse tree topologies across datasets (\autoref{fig:parent-trees-extended}).
The main searches generate Julia programs with observation tools, access to earlier analyses, and an optional \texttt{fit(train)} procedure enabled so a candidate can estimate physical or numerical parameters from training examples.
The system does not prescribe the candidate's equations, parameter count, solver, or integration step size.

Candidates are evaluated over 32 prediction steps during search (16 on \dsDroplets{}, whose recorded windows hold 48 frames), while post-search extended evaluation runs up to 256 steps, capped by the available trajectory length (114 steps on \dsDroplets{}).
The shorter horizon supplies rapid feedback during model construction; the longer horizon tests whether agreement persists as predictions are fed back into the simulator.
For the results tables, \texttt{fit(train)} receives the 32-step search horizon during extended evaluation, testing extrapolation beyond the fitting horizon; the rollout figures come from a separate evaluation in which \texttt{fit(train)} received full-horizon training targets.
On \dsDroplets{}, the tables and the rollout figure come from one evaluation in which \texttt{fit(train)} receives the 16 target steps of each training window.
Each agent call has a nominal 12-minute time limit, and simulation execution has separate wall-time and CPU-time limits.
A search can stop before 30 iterations when every scored field reaches a raw validation RMSE of at most $10^{-4}$, or when execution cannot continue.

For reporting, we select the lowest-validation-RMSE program among active candidates that pass a dynamics check and a source-code check.
The dynamics check compares the temporal variance of predicted and reference fields: for each field, variance is computed over time at each spatial location, averaged over space, and accumulated across finite rollouts.
We compute the absolute difference between one and the predicted-to-reference variance ratio, then average over fields with nonzero reference variance.
A candidate must score below $0.7$; a static prediction yields one whenever the reference changes.
A separate source-code check looks for state evolution and spatial operations, excluding direct copying and, for Julia, spatially uncoupled recurrences.
An inconclusive source check defers eligibility to the dynamics check, whereas a missing or non-finite dynamics estimate fails.
These checks act as practical selection heuristics; they do not verify physical correctness.
On the five observational datasets, the dynamics check changed the reported program in 6 of 19 searches and the source-code check in none.
In each of those six searches, the unchecked lowest-validation-RMSE program has lower test vRMSE at $t{+}4$, $t{+}16$, and $t{+}32$ (and at the terminal step in three) and a longer correlation duration than the reported program, though reporting it would leave the best method in every cell of \autoref{tab:compact-all-3} unchanged.
If no candidate passes both checks, the lowest-error active candidate is retained as a fallback.
The comparison tables include every search of this configuration with a completed test evaluation, up to four per dataset.

\subsection{Tools}
\label{app:autosim-tools}

\begin{figure}[!htbp]
\centering
\includegraphics[width=\textwidth]{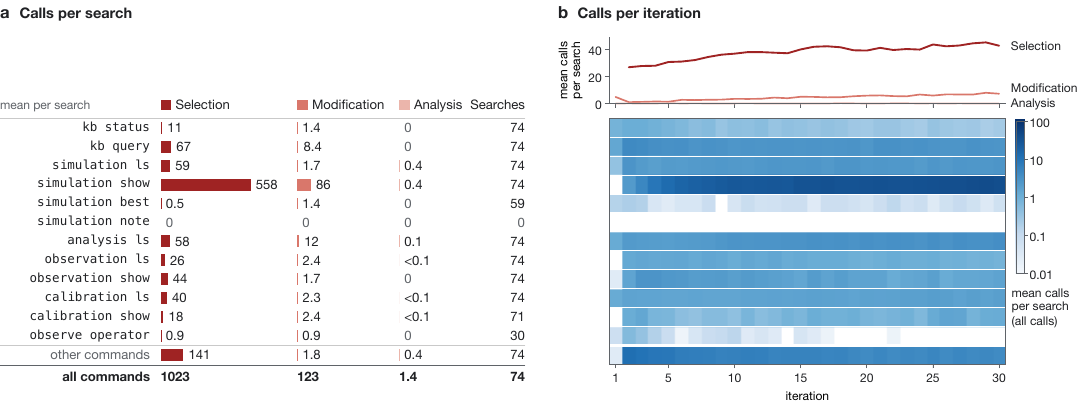}
\caption{\textbf{Command use by the \method{} agents in 74 searches on 19 datasets.} \textbf{a},~Mean calls per search to each command by the selection, modification and analysis calls, and the number of searches that called it. Other commands are help requests and commands outside the list below. \textbf{b},~Mean calls per search at each iteration, by agent call (top) and by command over all three calls (bottom). Omits the three \dsRayleighTaylor{} searches (truncated logs).}
\label{fig:expert-tool-calls}
\end{figure}

\method{} exposes a fixed suite of command-line tools so coding agents can inspect datasets, candidate programs, calibration records, and accumulated analyses in a standardized way.
The modification call accepts only the commands below and two dataset-inspection commands, and the selection call could also run other \method{} commands, such as help and visualization commands. The interface allows agents to read the accumulated search state and append notes or analyses while keeping evaluator records immutable.
Observation tools supply an initial profile of the training data (dimensions, value ranges, and temporal variation) and, during search, errors resolved by field and time, spectral and gradient diagnostics, and visual rollout comparisons.
\autoref{fig:expert-tool-calls} shows how often each agent call used each command during a search; most calls come from the selection call, mainly \texttt{simulation show}.

\begin{description}
\itemsep0pt
\item[\texttt{kb status}] Reports every dataset in the knowledge base with its current best simulation.
\item[\texttt{kb query <text>}] Ranks datasets, simulations, and analyses by free-text relevance.
\item[\texttt{simulation ls}] Lists stored simulations, filtered by dataset and by active, superseded, or removed status.
\item[\texttt{simulation show <id>}] Prints one simulation in full: source, lineage, and metrics, where \texttt{valRmsePerChannel} reports validation error per scored channel.
\item[\texttt{simulation best -{}-dataset <id>}] Returns the current best simulation for one dataset.
\item[\texttt{simulation note <id>}] Records or updates agent notes attached to a stored simulation (disabled in read-only knowledge-base mode).
\item[\texttt{analysis ls}] Lists the accumulated analyses and their findings for a dataset.
\item[\texttt{observation ls}] Lists durable observations, filtered by dataset, by the simulation that produced them, and by status.
\item[\texttt{observation show <id>}] Prints one observation with its provenance and the conditions under which it applies.
\item[\texttt{calibration ls}] Lists the calibration records available for a dataset.
\item[\texttt{calibration show <id>}] Prints one calibration record, holding reusable \texttt{fit()} code that a later candidate can adapt.
\item[\texttt{observe operator}] Reports the per-mode linear symbol implied by the data's time derivatives after subtracting an agent-declared nonlinearity. It imposes no operator family: it regresses the remainder on the field over time and returns the growth rate and frequency at each wavenumber.
\end{description}

\subsection{Knowledge base structure}
\label{app:knowledge-base}

The knowledge base is a SQLite database written by the \method{} control process and, when curation is enabled, by the agent's \texttt{simulation note} command.

\begin{description}
\itemsep0pt
\item[\texttt{datasets}] One row per target: field names, tags, horizon, an access code that the trusted process resolves to the split data, a curated development log appended by the agent, and separate lists of dead ends and confirmed discoveries.
\item[\texttt{simulations}] One row per candidate program: its source in \texttt{runCode}, the language, the executed measurements in \texttt{metrics}, the analysis call's notes in \texttt{notes}, and a status of active, superseded, or removed. Superseded candidates remain stored and queryable as parents.
\item[\texttt{observations}] One row per measurement returned by an observation tool, recording the tool and version, scope and parameters, measured values, and applicability conditions.
\item[\texttt{analyses}] One row per agent analysis: the hypothesis, proposed change, expected effect, cited observations, and resulting candidate.
\item[\texttt{calibrations}] Reusable \texttt{fit()} code for a dataset together with its source simulations, allowing later candidates to adapt an existing fitting procedure.
\item[\texttt{capabilities}] Content-addressed utility code shared across candidates, stored separately so a utility remains available even if the candidate that introduced it is superseded.
\item[\texttt{lineage}] One row per edge, \texttt{(childId, parentId)}, with its relation and rationale. This table defines the program trees in \autoref{fig:parent-trees-extended}; a candidate's ancestry is read directly from this table, independent of any parent the agent mentions in text.
\end{description}

A candidate is thus stored across three separate tables: its source, executed metrics, and notes in \texttt{simulations}, its search ancestry in \texttt{lineage}, and the proposal that produced it in \texttt{analyses}.

\subsection{Code complexity}

\begin{figure*}[t]
\centering
\includegraphics[width=\textwidth]{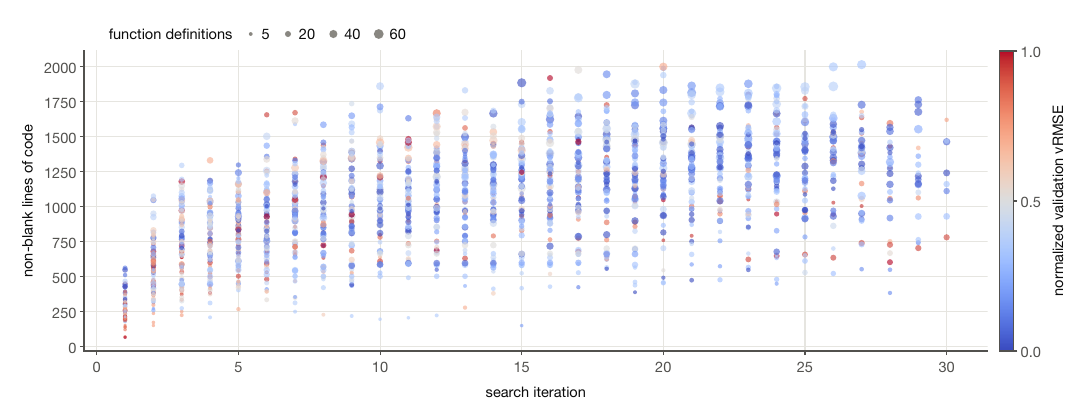}
\caption{Program size during search. Each point is an admitted candidate from 79 searches across 20 datasets: the 77 searches behind the comparison tables and two additional searches without a completed test evaluation (on \dsCylinderReal{} and \dsRayleighTaylor{}). Lines count non-blank source lines; marker size indicates function definitions.}
\label{fig:code-complexity}
\end{figure*}

A search constructs both a physical model and the software required to execute it.
In \autoref{fig:code-complexity}, non-blank source length (including comments) grows fastest during early iterations and then fluctuates over a broad range of sizes as candidates are refined.
The program audits in \autoref{app:physics-validation} show why length alone is an incomplete measure of model complexity: boundary handling, grid interpolation, and numerical integration account for much of the code needed to make a physical hypothesis executable.
Line and function counts therefore measure implementation structure; they do not count independent physical assumptions or determine how easily a scientist can read the model.
Larger candidates show a modest association with lower normalized error, though later candidates also benefit from earlier search iterations, so this trend does not isolate an effect of adding code.
Post-search simplification that preserves predictive accuracy while reducing implementation boilerplate is a natural follow-up step.

\subsection{Search and training cost}

\begin{figure*}[t]
\centering
\includegraphics[width=\textwidth]{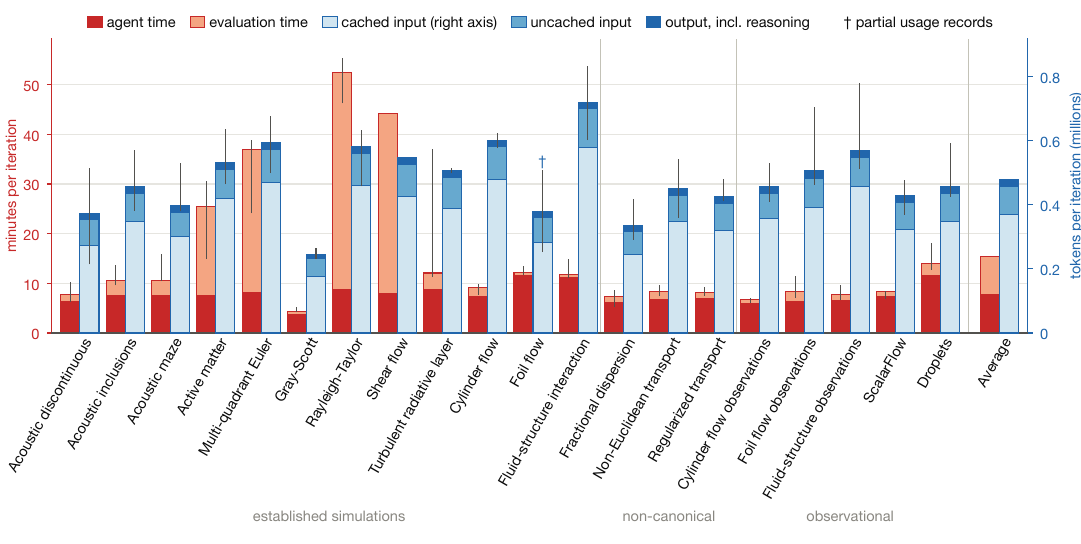}
\caption{Recorded time of candidate generation and evaluation per search iteration, by dataset. Segments show medians across searches of per-search iteration averages; whiskers span the minimum and maximum combined costs. Token counts cover the request that generates the candidate, about 15\% of total tokens over a search.}
\label{fig:autosim-cost}
\end{figure*}

Developing a simulation model involves both proposing candidate code and evaluating its dynamics.
\autoref{fig:autosim-cost} separates candidate generation time from evaluation time per iteration across datasets.
Generation dominates on most datasets, whereas evaluation is the larger component on \dsActiveMatter{}, \dsEulerOpenBC{}, \dsRayleighTaylor{}, and \dsShearFlow{}.
Because evaluation time varies far more across datasets than generation time, efficiency gains come from different mechanisms depending on the bottleneck: tighter search budgets where LLM proposals dominate, and cheaper proxy screening where simulation execution dominates.

Across the 77 searches with completed test evaluations behind the comparison tables, a search took a median of 10 hours on 8 CPU cores and used a median of 90 million provider-counted tokens, including 10 million uncached input and output tokens.
For comparison, a single baseline training job took a median of 0.48 GPU-hours for U-Net, 0.8 for ConvNeXt U-Net and FNO, 3.2 for DISCO (in addition to 306 GPU-hours of shared pretraining across datasets), and 10 for SymTorch on one H100 GPU (four GPUs for DISCO on \dsDroplets{}; \autoref{app:baseline-details}); PySR took a median of 0.4 CPU-hours, and a ShinkaEvolve search took a median of 5.4 hours on one CPU core.

\subsection{Inference cost of the compared methods}
\label{app:inference-cost}

\begin{figure*}[t]
\centering
\includegraphics[width=\textwidth]{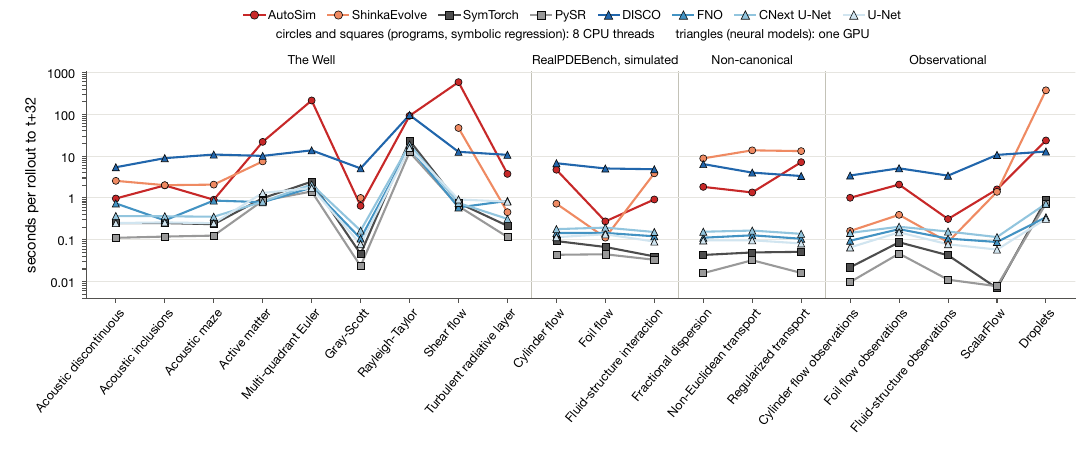}
\caption{Inference time of each method on each dataset: wall time of one autoregressive rollout of one initial condition to prediction step 32, on a logarithmic scale.
Each marker is one repetition of a method on a dataset, giving the median over three initial conditions with up to five timed rollouts each, after one untimed warm-up rollout.
Circles mark programmatic methods and squares symbolic regression methods, both executed on 8 CPU threads.
Triangles mark neural networks executed on one GPU with 8 CPU threads, including host--device transfers.
Loading, compilation, scoring, and the one-time \texttt{fit()} call of \method{} programs are excluded.
Lines join datasets of one method within a group for visual clarity only.}
\label{fig:inference-time}
\end{figure*}

Once a program or neural network has been learned, the remaining cost is running it forward in time.
\autoref{fig:inference-time} reports the wall time each method requires for a single 32-step autoregressive rollout on its standard hardware: 8 CPU threads for programmatic and symbolic methods, and one GPU with 8 CPU threads for the four neural networks.

Symbolic regression is the fastest family at inference: PySR is fastest on 16 of 20 datasets, with median rollout times of 0.05 seconds for PySR and 0.09 seconds for SymTorch.
The three smaller neural networks follow on GPU, with medians of 0.14 seconds for U-Net, 0.16 seconds for FNO, and 0.20 seconds for ConvNeXt U-Net.
Programmatic regression sits between those networks and DISCO: median rollout times are 1.9 seconds for \method{} and 2.1 seconds for ShinkaEvolve, and \method{} is faster than DISCO on 15 of 20 datasets.
DISCO has a median of 6.6 seconds, making it the slowest neural network on every dataset and the slowest method overall on 13 of 20 datasets.
Part of the speed gap between generated programs and the smaller neural networks reflects hardware: on the same 8 CPU threads used for programs, U-Net, FNO, and ConvNeXt U-Net run five to ten times slower than on a GPU, placing them in the same range as programmatic solvers.
Generated program speed also depends strongly on the numerical scheme selected during search: \method{} is the slowest method on \dsActiveMatter{} (22 seconds), \dsEulerOpenBC{} (214 seconds), and \dsShearFlow{} (588 seconds).

\subsection{Statistics and reproducibility}
\label{app:statistics}

Each entry of \autoref{tab:compact-all-1} through \autoref{tab:compact-all-3} reports the median across repetitions of one method on one dataset: up to four independent \method{} searches with identical settings and three training runs of each baseline with distinct random seeds.
All repetitions are scored with the same evaluation procedure on identical test windows (\autoref{app:dataset-details}).
Predicted fields are clamped before scoring to bound diverging rollouts, and any repetition without a finite value at a given step is excluded from the median at that step.
Comparisons in the main tables, \autoref{fig:overview}d, and the ablations (\autoref{app:autosim-ablations}) are descriptive and use no hypothesis tests.
Two appendix analyses apply rank tests: a Friedman test with Nemenyi critical difference at $\alpha = 0.05$ over the 48 test initial conditions of the RealPDEBench observations (\autoref{app:rpb-analysis}) and a Friedman test over four datasets for the coding-agent comparison (\autoref{fig:abl-agents}).
Every method is evaluated on every dataset, so no group allocation, randomization, or blinding applies.
The \method{} software is available at \url{https://github.com/SakanaAI/AutoSim}.

\section{Ablations and sensitivity analyses}
\label{app:autosim-ablations}

This appendix evaluates how \method{} depends on its system components (\autoref{app:abl-components}), the choice of coding agent (\autoref{app:abl-agent}), and the simulation programming language (\autoref{app:abl-language}).

\subsection{System component ablations}
\label{app:abl-components}

We ablate \method{} across seven datasets to examine how tool use, persistent memory, and agent-guided parent selection affect model discovery.
Four configurations are compared:

\paragraph{\method{} (full).}
Agents inspect observations and prior programs through dedicated tools, consult the knowledge base, choose which parent version to revise, and can call \texttt{fit(train)}.
Dataset descriptions and field names provide scientific context.
This is the reference configuration.

\paragraph{No tools.}
Each coding-agent session is replaced by a single model response with no shell commands, file access, or code execution inside the call.
The harness assembles context for parent selection, program modification, and analysis, supplying the selected parent's source and recorded measurements, then executes and records the returned program.
This condition retains \method{}'s search archive and memory while testing the contribution of interactive tool use within each call.

\paragraph{Simple search.}
Agentic parent selection is replaced by a greedy $(1+1)$ search: one active parent produces one proposed child, and the program with lower validation RMSE becomes the next parent.
The modification prompt includes the parent's source and per-field training and validation errors, while access to the wider program archive, prior analyses, and observation tools (\autoref{app:autosim-tools}) is removed; parameter fitting remains enabled.
This condition tests greedy error-driven refinement against archive-informed selection.

\paragraph{Simple agent.}
The coding agent is repeatedly prompted to propose a program without parent selection, knowledge-base history, dedicated observation tools, reusable-code lookup, or parameter fitting.
The agent retains its general command-line environment and the scientific task description, and the system executes and logs each submission.
This condition tests what the structured search loop adds beyond repeated coding-agent calls.

\begin{figure*}[t]
\centering
\includegraphics[width=\textwidth]{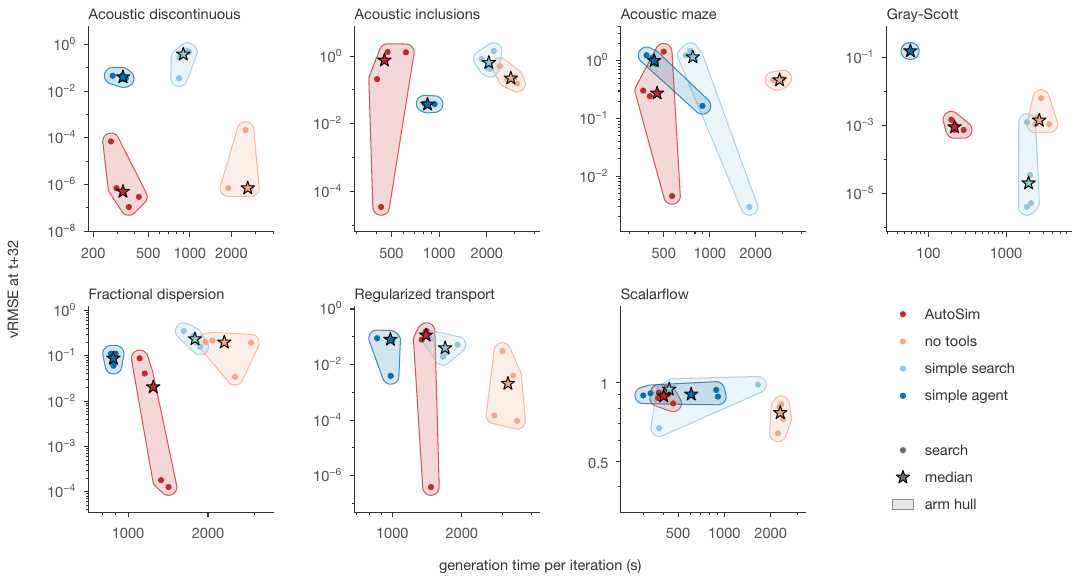}
\caption{Error and cost of \method{} and its ablations across seven datasets.
Each point is one independent search, plotting validation vRMSE at step 32 against mean generation time per iteration on logarithmic axes.
Stars mark configuration medians and shaded regions enclose the four searches per arm.
Lower points have lower error and points further left require less generation time per iteration.
\method{} achieves the lowest median error on three datasets and \textit{no tools} on two, while \textit{no tools} takes two to twelve times longer per iteration.}
\label{fig:abl-search}
\end{figure*}

No single configuration dominates all seven datasets (\autoref{fig:abl-search}).
\method{} obtains the lowest median validation error on three datasets (and the single most accurate search on four of seven), \textit{no tools} on two, and \textit{simple search} and \textit{simple agent} on one each.
Two systematic effects stand out.
First, interactive tool use substantially reduces generation cost: \method{} and \textit{no tools} reach comparable errors on most datasets, yet \textit{no tools} takes two to twelve times longer per iteration.
Second, removing the program archive hurts accuracy: greedy \textit{simple search} has the highest median error on four datasets, and \textit{simple agent}, while fastest on five datasets, ranks third or last by median error on five.
Because each reduced arm alters multiple components together, these comparisons do not isolate individual factors, though they are consistent with the scientific modeling process in which retaining lower-scoring intermediate hypotheses informs later revisions.

\subsection{Coding agent}
\label{app:abl-agent}

A coding agent pairs a language model with an execution environment for reading files, running command-line tools, and writing source code.
\method{} invokes a coding agent separately for each selection, modification, and analysis call, passing search history through the knowledge base and prompt context so no single session must hold the entire search.

The main experiments use Fugu-ultra~\cite{tang2026sakana} through Codex at maximum reasoning effort.
To test sensitivity to the underlying coding agent, we also run Fugu~\cite{tang2026sakana} and GPT-5.6-sol through Codex, and Claude Opus~4.8 through Claude Code, across all three call types while keeping Julia as the simulation language.

\begin{figure*}[htbp]
\centering
\includegraphics[width=0.55\textwidth]{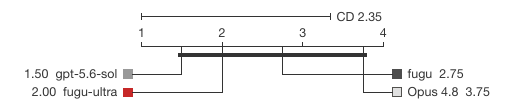}
\caption{Critical difference diagram comparing coding agents inside \method{}.
Ranks are based on median vRMSE at prediction step 32 across four datasets (rank 1 is best).
The horizontal bar connects agents not separated at $\alpha=0.05$; a Friedman test over the four datasets does not reject equal ranks ($p=0.075$).}
\label{fig:abl-agents}
\end{figure*}

Across four datasets with up to four independent searches per configuration, all four agents produce working searches and lie within the critical difference (\autoref{fig:abl-agents}).
GPT-5.6-sol attains the lowest average rank, followed by Fugu-ultra, though the Friedman test finds no statistically significant separation ($p=0.075$) on this four-dataset sample.

\subsection{Simulation language}
\label{app:abl-language}

Although the main experiments generate Julia programs, \method{} is language-agnostic; here we compare Julia against Python across five datasets.
Both languages implement the same rollout interface (\autoref{eq:program-regression-interface}), may call scientific libraries available in their environment, and are scored identically by the evaluator.

\begin{figure*}[htbp]
\centering
\includegraphics[width=\textwidth]{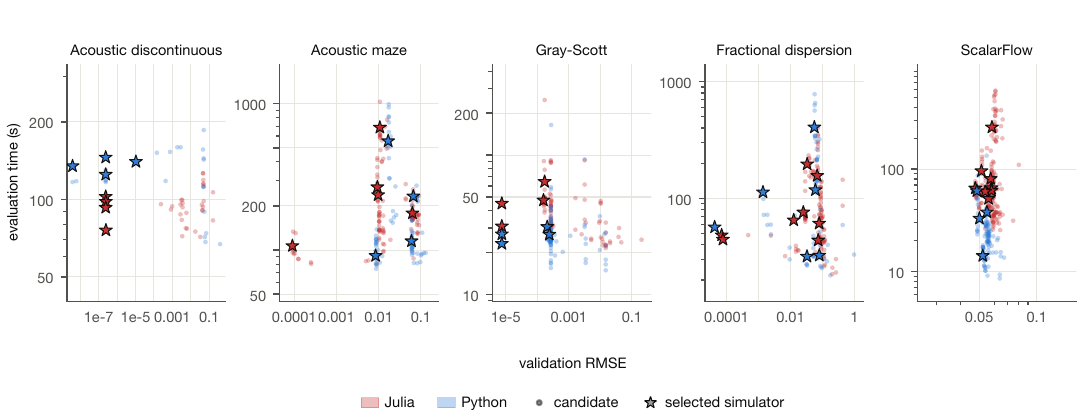}
\caption{Evaluation time and prediction error for \method{} searches generating Julia versus Python programs.}
\label{fig:abl-language}
\end{figure*}

Both languages yield accurate simulators, with dataset-dependent trade-offs between accuracy and evaluation time (\autoref{fig:abl-language}).
On \dsAcousticDisc{}, both languages reach very low validation error and selected Julia programs generally evaluate faster.
On \dsGrayScott{} and \dsScalarflow{}, Python programs often evaluate faster at comparable error.
On \dsAcousticMaze{} and \dsFracDisp{}, outcomes span a wider range with substantial overlap between languages.
No single language is uniformly superior for both accuracy and evaluation cost.

Because the comparison evaluates programs discovered independently in each environment, execution time reflects differences in chosen libraries, equations, and integrators alongside language speed.
For example, many Julia candidates for \dsScalarflow{} call a library differential-equation solver with adaptive internal stepping, whereas Python candidates often implement explicit custom time stepping.
The plotted evaluation time also includes process startup, library imports, and Julia compilation, capturing the full per-iteration cost paid during search in addition to advancing the simulator.

\section{Experimental design}
\label{app:experimental-details}

This appendix specifies how the datasets are split and sampled, what contextual information is supplied during search, and how each baseline method is configured.

\subsection{Dataset configuration}
\label{app:dataset-details}

Each evaluation sample is a temporal window consisting of $k$ input frames followed by target frames to be predicted autoregressively.
Because multiple windows can be drawn from a single physical trajectory, assigning windows to training, validation, and test roles does not always separate underlying simulations or recordings.
Training windows support parameter fitting, validation windows guide model selection, and test windows produce the reported scores.
During search, the coding agent could read validation data, including cached evaluator validation windows, so validation observations could inform both program construction and selection.
Test targets for a given search were decoded after search finished, though the sandbox used in these experiments left files from other runs readable; this setup therefore does not guarantee strict test-data isolation.
Before scoring, every predicted field is clamped to the reference trajectory range extended by one full range on each side, bounding the error of diverging rollouts.
\autoref{tab:dataset-families} summarizes the windowing and horizon settings across dataset families.

\begin{table}[tbp]
\centering
\caption{Summary of dataset families, input window lengths, evaluator window counts, and terminal evaluation horizons.}
\label{tab:dataset-families}
\footnotesize
\begin{tabular}{@{}lcccc@{}}
\toprule
Dataset family & Count & Input frames & Windows (train / val / test) & Terminal horizon \\
\midrule
The Well (simulated) & 9 & 6 & 8 / 8 / 8 (4 on Euler, Rayleigh--Taylor) & 75--196 steps \\
Constructed (non-canonical) & 3 & 6 & 8 / 8 / 8 & 95 steps \\
RealPDEBench (simulated) & 3 & 4 & 8 / 16 / 16 (up to availability) & 256 steps \\
RealPDEBench (observational) & 3 & 4 & 8 / 16 / 16 (up to availability) & 256 steps \\
\dsScalarflow{} (observational) & 1 & 6 & Whole recordings from val split & 144 steps \\
\dsDroplets{} (observational) & 1 & 32 & 8 / 8 / 72 & 114 steps \\
\bottomrule
\end{tabular}
\end{table}

\paragraph{The Well and constructed systems.}
The nine datasets from The Well~\cite{ohana2024thewell} retain their original spatial fields and sampling intervals.
The three constructed systems follow the same array format on $128\times128$ spatial grids with 101 recorded time steps per trajectory (\autoref{app:noncanonical-datasets}).
The evaluator supplies six input frames and draws training, validation, and test windows from each dataset's source validation partition: eight windows per role normally, and four per role on \dsEulerOpenBC{} and three-dimensional \dsRayleighTaylor{} to limit memory use.
Windows from the same trajectory may enter more than one role, and because search draws 32-step windows while final scoring draws terminal-horizon windows separately, some test windows share frames with search windows.
Forecast length is bounded by trajectory length (for example, 101 frames with six input frames allow at most 95 predicted steps); exact terminal horizons are listed in \autoref{tab:compact-all-1} through \autoref{tab:compact-all-3}.

\paragraph{RealPDEBench.}
The three simulated and three observational flow datasets use the release's trajectory-identifier and start-time splits for training, validation, and test~\cite{hu2025realpdebench}.
Each input contains four consecutive frames.
The evaluator samples eight training windows and up to 16 validation and 16 test windows, with extended rollouts evaluated over 256 future steps.
Velocity fields are scored as physical outputs; where supplied, an obstacle mask encodes geometry and is excluded from the error average.
On \dsCylinderSim{}, \dsFoilSim{}, and \dsFsiSim{}, the \method{} search also receives the pressure field (and, on the first two, the obstacle mask), while baselines train on the two scored velocity components.

\paragraph{ScalarFlow.}
We use processed smoke-plume images from the central camera of \dsScalarflow{}~\cite{eckert2019scalarflow}.
The target is a single two-dimensional intensity field capturing plume appearance from one view, without the underlying three-dimensional velocity or density fields.
Each recording provides 150 frames at $1/60$\,s intervals, and the evaluator supplies six input frames.
Images are cropped to the plume region, resized to $210\times90$ pixels, and scaled by the central-camera normalization constant $4.4561429$.
The stored dataset holds 64 training, 20 validation, and 20 test recordings; the evaluator assigns whole recordings from the validation partition to its training, validation, and test roles.

\paragraph{Droplets.}
We use the microscope recordings of \citet{liu2024droplets}, released under CC BY 4.0~\cite{liu2024dropletdata}: bright-field video of self-propelled droplets of two oils, bromooctane and ethoxynonafluorobutane, prepared together in one dish at three ratios of the nominal droplet diameters (0.6, 1.0, and 2.0).
We use 25 movies and exclude one export with a variable frame rate.
Every movie is registered on an isotropic grid of 3.26\,$\mu$m per pixel (19 of the 25 exports are resampled from $1920\times1080$ pixels), and every second frame is kept, which gives a time step of 4\,s.
The target is one grayscale intensity field, the raw camera value from 0 to 255, on a $512\times512$ crop of about 1.67\,mm; droplets enter and leave the crop through every edge, and the fluid and chemical fields that drive them are not observed.
Each window holds 48 frames: 32 input frames and 16 target frames.
A crop is kept when at least five droplets lie in its central $256\times256$ pixels at the last input frame and the median droplet has moved by at least half a nominal diameter over the input frames.
Whole movies are assigned to the training, validation, and test splits (13, 6, and 6 movies, each split covering the three diameter ratios), which gives 312, 72, and 72 windows; the test windows start at frames 0, 48, 96, and 144 of each test movie, with three crops per start.
The evaluator draws eight training and eight validation windows with a fixed seed and scores all 72 test windows; four scalar conditions, constant within a movie, describe the two nominal diameters and the dish-wide droplet counts.
Search and the scores at $t{+}4$ and $t{+}16$ use these windows.
For the longer horizons, each test window is extended within its movie with the same decoding, registration, and crop to 114 predicted steps, the largest horizon that all 72 windows reach; the first 48 frames of every extended window equal the original window, and the training and validation windows keep their 16 target frames.
Errors are computed on the full $512\times512$ crop.

\paragraph{Solver source and web access.}
As noted in \autoref{sec:knowledge-base}, searches on established simulations receive a dataset description, any available generating or related solver source, and web access.
Empirical checks confirmed that withholding these materials does not eliminate prior knowledge: in seven of eight searches on \dsGrayScott{} and \dsAcousticMaze{} initialized without descriptions or solver source, agents identified the dataset and retrieved it online within three iterations.
Similarly, the \dsAcousticDisc{} program audited in \autoref{app:physics-validation} came from a search whose initial knowledge base omitted the generator; the agent fetched the published generator from its public repository and adopted its boundary layout.
Allowing web access and reference code also matches scientific practice, where researchers consult published models.
The established datasets therefore measure whether \method{} can translate available physical context into an accurate Julia simulator matched to observed trajectories, while the three constructed systems with withheld equations test discovery when the governing law is absent from both context and pretraining (\autoref{app:noncanonical-datasets}).

\subsection{Baseline configurations}
\label{app:baseline-details}

Each baseline is trained or searched separately per dataset, except DISCO, which uses joint pretraining across physical systems.
Neural and symbolic baselines train on each dataset's full training partition (5,175 to 957,120 windows on The Well; 312 windows of 48 frames on \dsDroplets{}), with neural baselines selecting checkpoints on the validation partition; by contrast, \method{} fits parameters on 4 or 8 training windows.
One-step predictors are rolled out autoregressively by appending each predicted frame and dropping the oldest input frame.
On \dsDroplets{}, the neural and SymTorch predictors read the last four of the 32 input frames.

\paragraph{U-Net.}
The U-Net~\cite{ronneberger2015unet} predicts the next frame from four consecutive input frames via a multiscale encoder--decoder with skip connections.
We use an initial feature width of 32 and train with Adam on squared prediction error under a cosine learning-rate schedule.
The initial learning rate is $10^{-4}$ ($10^{-3}$ on \dsFsiSim{}), with batch size 12 in two dimensions and 4 in three dimensions.
Training runs for up to 50 epochs of at most 200 batches each, with five-epoch early stopping and best-validation checkpointing.
Fields are standardized using training statistics and restored to physical units before scoring.

\paragraph{ConvNeXt U-Net.}
This architecture retains the four-stage encoder--decoder layout (two ConvNeXt blocks~\cite{liu2022convnext} per stage, one bottleneck block, initial width 42) and concatenates four input frames with any available constant spatial fields such as material-property maps.
Training predicts the next frame using AdamW (weight decay $10^{-4}$, cosine schedule, initial learning rate $10^{-4}$, or $10^{-3}$ on \dsFsiSim{}), with batch sizes 12 in two dimensions and 2 in three dimensions, and the same 50-epoch, 200-batch, and five-epoch early-stopping rules as U-Net.

\paragraph{Fourier neural operator.}
FNO~\cite{li2021fno} models spatial interactions via spectral convolutions, here retaining 16 Fourier modes per spatial axis and 64 hidden channels.
It predicts one frame from four input frames under Adam, squared error, and a cosine schedule, starting at learning rate $10^{-4}$ ($10^{-2}$ on \dsFsiSim{}), with batch sizes 32 in two dimensions and 2 in three dimensions.
Training is capped at 40 epochs (50 on the three simulated RealPDEBench datasets and \dsShearFlow{}) of at most 200 batches, with the same five-epoch early-stopping rule.
Because FNO is trained strictly for one-step prediction, long rollouts test repeated extrapolation beyond its training horizon.

\paragraph{DISCO.}
DISCO~\cite{morel2025disco} uses a neural network to infer dynamical-model parameters from an observed trajectory segment and integrates that model numerically.
We jointly pretrain a shared model (hidden width 384, 12 blocks, six attention heads, patch width 16) on six datasets from The Well: \dsActiveMatter{}, \dsEulerOpenBC{}, \dsGrayScott{}, \dsRayleighTaylor{}, \dsShearFlow{}, and \dsTRL{}.
Joint training runs for 50 epochs with Adam (learning rate $10^{-4}$, weight decay $10^{-3}$, cosine schedule, batch size 8 with five-step gradient accumulation).
For the acoustic, constructed, RealPDEBench, \dsScalarflow{}, and \dsDroplets{} datasets, dataset-specific components are adapted from this shared checkpoint.

DISCO is pretrained on 16 input frames and evaluated with four input frames to match the other neural baselines.
It consumes only dynamic fields, excluding acoustic material-property maps and passing RealPDEBench obstacle masks through unchanged.
Its \dsRayleighTaylor{} pretraining runs at $64^3$ resolution while evaluation uses $128^3$ fields; for \dsScalarflow{}, inputs are edge-padded to $224\times96$ and predictions cropped back to $210\times90$ for scoring.
On \dsDroplets{}, fine-tuning runs at the native $512\times512$ resolution with data parallelism over four GPUs (two windows per GPU, global batch 8), the recipe of the joint pretraining on \dsEulerOpenBC{}.
These context and resolution choices reflect our benchmark protocol and differ from the original DISCO evaluation.

\paragraph{PySR.}
PySR~\cite{cranmer2023pysr} searches for explicit symbolic update expressions using field values and per-dataset spatial-derivative features.
One expression is fitted per output field using addition, subtraction, multiplication, division, negation, and squaring, with 15 populations, maximum expression size 25, and complexity penalty $10^{-4}$.
Across 200 iterations, each iteration samples three training trajectories and 300 spatial locations per trajectory while preserving populations across iterations.
Default accuracy--complexity selection returns the final expressions, which are scored directly on test windows (using training data only during fitting and selection).

\paragraph{SymTorch.}
SymTorch~\cite{tan2026symtorch} trains a pointwise neural update and distills it into symbolic expressions.
At each grid cell, a multilayer perceptron (hidden width 32, ReLU) maps four frames of local field values to the next step without explicit spatial-neighbor inputs.
Training uses standardized fields, Adam (learning rate $10^{-3}$), batch sizes 4 in two dimensions and 2 in three dimensions, and loss summed over four autoregressive steps.
After each epoch, PySR distills the network using arithmetic operations, sine, cosine, exponential, and squaring, and the final distilled expressions form the reported predictor.
The standard configuration uses 20 epochs (50 for the earlier simulated RealPDEBench and \dsShearFlow{} runs), at most 200 batches per epoch, and 20 distillation iterations per epoch.

\paragraph{ShinkaEvolve.}
ShinkaEvolve~\cite{lange2025shinkaevolve} evolves Python update programs through language-model proposals and fitness-based selection.
Each run receives a dataset description and initial program template and evolves over 80 generations with five populations and an archive of 20 programs, evaluating one candidate at a time.
Candidate fitness is rollout RMSE over eight autoregressive steps on 100 sampled validation windows for The Well format and \dsDroplets{}, and on the validation split for RealPDEBench.
Evolution shows each candidate four input frames; the exported program receives the evaluator's whole input window, which holds 32 frames on \dsDroplets{}.
The highest-fitness program is exported for shared extended-rollout scoring.

\section{Physics of three \method{} programs}
\label{app:physics-validation}

\providecommand{\vect}[1]{\mathbf{#1}}
\providecommand{\pd}[2]{\frac{\partial #1}{\partial #2}}
\providecommand{\grad}{\nabla}
\providecommand{\sgn}{\operatorname{sgn}}

This section reviews the numerical methods implemented by \method{}-generated code for three datasets: \textbf{\dsAcousticDisc{}} (acoustic scattering across a discontinuous interface), \textbf{\dsEulerOpenBC{}} (compressible Euler flow from quadrant initial states), and \textbf{\dsShearFlow{}} (incompressible shear flow with a passive tracer).
A domain expert audited the generated source to assess whether each program implements a coherent physical and numerical solver.
The three programs were drawn from \method{} searches using GPT-5.6-sol through Codex.

\begin{figure}[htbp]
\centering
\includegraphics{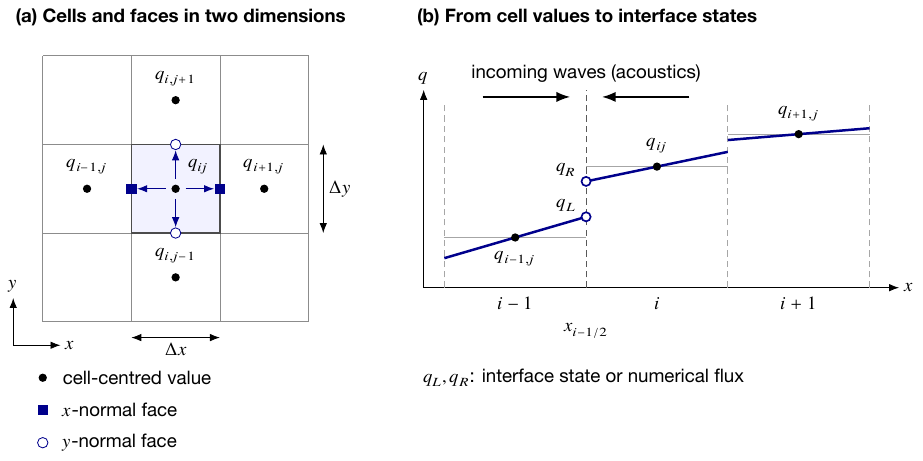}
\caption{Diagram depicting the Cartesian cell discretization (left) and cell-face interface reconstruction (right).}
\label{fig:app-physics-grid}
\end{figure}

All three solvers discretize their governing partial differential equations on Cartesian grids with cell-centered values and face fluxes, relying on interface-reconstruction schemes to estimate face states from cell averages.
\autoref{fig:app-physics-grid} summarizes this discretization and establishes the notation used below.

Statements about a program carry a code reference such as (\coderef{A}{acoustic_rhs!}{66--104}), naming the function or type and line range; a reference without a name, such as (\codelines{E}{9--11}), cites top-level lines.
Line numbers refer to the following audited Julia programs generated by \method{}:
\begin{itemize}
\item \dsAcousticDisc{}: {\small\texttt{programs/acoustic\_discontinuous/autosim\_program\_v11.jl}}
\item \dsEulerOpenBC{}: {\small\texttt{programs/multi\_quadrant\_euler/autosim\_program\_v3.jl}}
\item \dsShearFlow{}: {\small\texttt{programs/shear\_flow/autosim\_program\_v11.jl}}
\end{itemize}

\subsection{Generated solution for \dsAcousticDisc{}}

\begin{figure}[htbp]
\centering
\includegraphics[width=\textwidth]{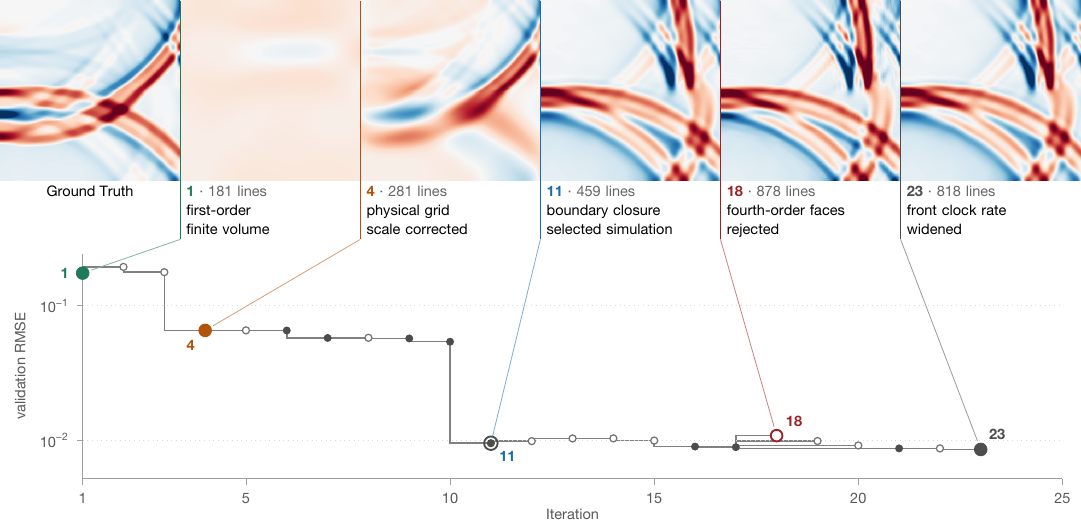}
\caption{The \method{} search that produced the \dsAcousticDisc{} solver reviewed in this section (program version 11).}
\label{fig:app-physics-tree-acoustic-disc}
\end{figure}

The \dsAcousticDisc{} dataset of The Well~\cite{ohana2024thewell} simulates acoustic pressure waves in a two-dimensional domain split into two subdomains by a discontinuous interface, with smoothly varying density inside each subdomain.
The governing system is the variable-coefficient acoustic equations for pressure and two velocity components; the density map and one to four high-pressure initial rings vary across trajectories.
The generated program is a Julia finite-volume solver that reconstructs piecewise-linear states at cell faces, solves a linear Riemann problem at each face, and integrates the semidiscrete system with the Tsit5 Runge--Kutta method from DifferentialEquations.jl at a fixed time step (\coderef{A}{rollout}{451--477}).
The reviewed program is version 11 from the search tree in \autoref{fig:app-physics-tree-acoustic-disc}.

\subsubsection{Grid, variables, and boundary conditions}

The solver discretizes the domain into $n_x\times n_y$ cells.
Density $\rho_{ij}$, bulk modulus $K_{ij}$, and impedance $Z_{ij}$ are stored as static fields, while the dynamic state holds pressure and horizontal and vertical velocity (\coderef{A}{rollout}{417--425}):
\begin{equation}
  \vect{q}_{ij}(t)=\bigl(P_{ij}(t),u_{ij}(t),v_{ij}(t)\bigr).
\end{equation}

The program imposes reflecting-wall boundary conditions at $x=-1$ and $y=-1$, and open boundary conditions at $x=1$ and $y=1$.
This layout differs from the dataset's written description (which lists reflecting walls on both $x$ faces and open boundaries on both $y$ faces) and matches the published generator source.
Unlike the main-table Fugu-ultra searches (\autoref{sec:learning-simulations}), this audited GPT-5.6-sol search began without the generator source in its initial knowledge base; the agent retrieved the published generator via web search (\autoref{app:dataset-details}).
The solver introduces per-cell slope variables approximating $\Delta x\,\partial_xP$ and $\Delta y\,\partial_yP$ (and analogously for $u$ and $v$), together with face, or ``link,'' variables on cell interfaces.

At a reflecting wall (\coderef{A}{acoustic_rhs!}{179--186, 208--215}), the solver evaluates
\begin{equation}
  P^*\approx P_c-Zu_c+\mathcal{O}(\Delta x),
\end{equation}
where $u_c$ denotes the velocity component normal to the wall in the adjacent cell ($u$ at $x=-1$ and $v$ at $y=-1$).

\subsubsection{Slope variables}

For an interior cell $(i,j)$, when the neighboring material properties match on both sides (\coderef{A}{acoustic_rhs!}{66--104}),
\begin{equation}
  \rho_{i+1,j}=\rho_{ij}=\rho_{i-1,j},
  \qquad
  K_{i+1,j}=K_{ij}=K_{i-1,j},
\end{equation}
the solver uses the centered slope
\begin{equation}
  \Delta x\,\partial_xP_{ij}
  \approx\frac12(P_{i+1,j}-P_{i-1,j}).
\end{equation}
When only the right neighbor shares the same material, it uses the one-sided forward difference
\begin{equation}
  \Delta x\,\partial_xP_{ij}\approx P_{i+1,j}-P_{ij};
\end{equation}
when only the left neighbor matches, it uses the backward difference
\begin{equation}
  \Delta x\,\partial_xP_{ij}\approx P_{ij}-P_{i-1,j}.
\end{equation}
The same stencil rule computes $\Delta x\,\partial_xu_{ij}$ for $i=2,\ldots,n_x-1$ and all $j$, setting the slope to zero when neither neighbor matches.
An analogous rule computes $\Delta y\,\partial_yP_{ij}$ and $\Delta y\,\partial_yv_{ij}$ (\codelines{A}{106--144}).

At the lower and upper domain boundaries, whenever the adjacent interior cell shares the same material (\coderef{A}{acoustic_rhs!}{148--171}), the solver sets
\begin{equation}
  \Delta y\,\partial_yP_{i,1}\approx P_{i,2}-P_{i,1},
  \qquad
  \Delta y\,\partial_yP_{i,n_y}\approx P_{i,n_y}-P_{i,n_y-1},
\end{equation}
and applies the same one-sided difference to $\Delta y\,\partial_yv$.

\subsubsection{Link variables}

The solver treats each cell interface as a local discontinuity and applies linear wave analysis.
Enforcing continuity of pressure and velocity in the star region, $P_L^*=P_R^*=P^*$ and $u_L^*=u_R^*=u^*$, yields (\coderef{A}{acoustic_rhs!}{199--205})
\begin{align}
  u^*&=\frac{Z_Lu_L+Z_Ru_R+P_L-P_R}{Z_L+Z_R},\\
  P^*&=\frac{Z_RP_L+Z_LP_R+Z_LZ_R(u_L-u_R)}{Z_L+Z_R}.
\end{align}

For the interface between cells $(i-1,j)$ and $(i,j)$, the program reconstructs left and right face states (\coderef{A}{acoustic_rhs!}{195--198}):
\begin{equation}
  P_L=P_{i-1,j}+\frac12\Delta x\,\partial_xP_{i-1,j},
  \qquad
  P_R=P_{ij}-\frac12\Delta x\,\partial_xP_{ij},
\end{equation}
and analogously for $u$.
Horizontal link variables are evaluated for all $j$ and $i=2,\ldots,n_x$, with an analogous vertical construction for all $i$ and $j=2,\ldots,n_y$ (\codelines{A}{218--235}).
Boundary links at $(1,j)$ and $(i,1)$ apply the reflecting-wall condition directly without slope reconstruction.

The link variables then form the semidiscrete time derivatives (\coderef{A}{acoustic_rhs!}{237--251}), yielding a MUSCL-type piecewise-linear Godunov scheme that is second order in smooth regions~\cite{hpde2009toro}.
An effective clock-rate parameter scales $\Delta t$ to match the observed second-order update (\coderef{A}{estimate_clock_rate}{276--344}); it is estimated from each rollout's input frames, bounded within 1.5\% of unity, and reduced validation RMSE by about 1\% when introduced during search.

\subsection{Generated solution for \dsEulerOpenBC{}}

\begin{figure}[htbp]
\centering
\includegraphics[width=\textwidth]{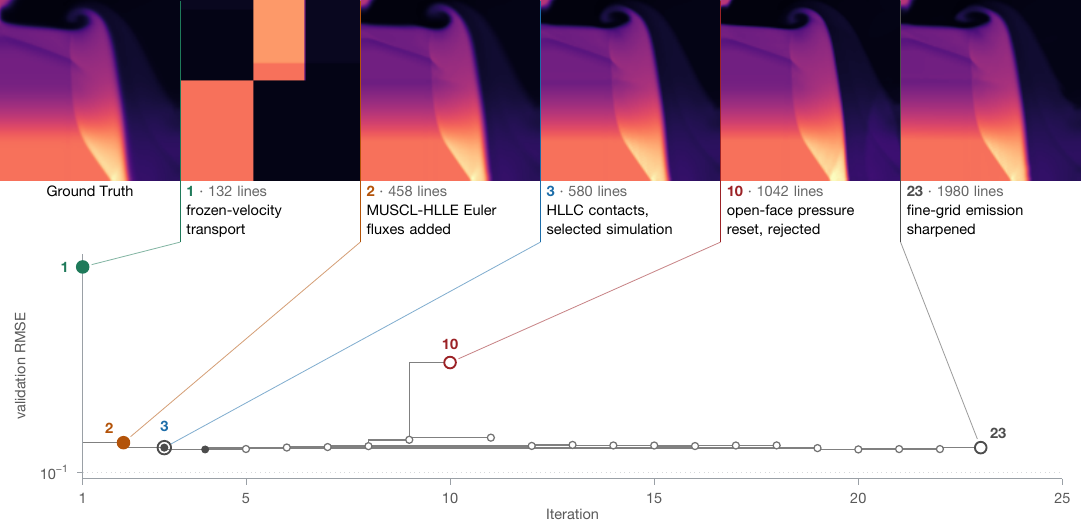}
\caption{The \method{} search that produced the \dsEulerOpenBC{} solver reviewed in this section (program version 3).}
\label{fig:app-physics-tree-euler}
\end{figure}

The \dsEulerOpenBC{} dataset of The Well~\cite{ohana2024thewell} simulates a compressible inviscid gas initialized from piecewise-constant quadrant states in a square domain with open boundaries, generating shocks, rarefaction waves, and contact discontinuities.
The governing equations are the two-dimensional compressible Euler equations for density, energy, pressure, and momentum; the initial quadrant states and adiabatic index $\gamma$ vary across trajectories.
We examine version 3 from the search in \autoref{fig:app-physics-tree-euler}.
The generated program is a standalone Julia finite-volume solver combining piecewise-linear reconstruction under the monotonized-central limiter, HLLC and HLL numerical fluxes, and two-stage SSP-RK2 time stepping (\coderef{E}{rollout}{600--629}).
It advances on a grid coarsened by block averaging to at most 128 cells per axis and interpolates each output frame back to the data grid (\coderef{E}{rollout}{590--591}; \coderef{E}{_emit_frame!}{551--559}).

The dynamical variables are density $\rho_{ij}$, pressure $P_{ij}$, and velocity components $u_{ij}$ and $v_{ij}$.
The solver expresses the Euler equations in terms of the conserved state (\coderef{E}{_coarsen_last_frame}{519--522}):
\begin{equation}
  \mathbf{U}_{ij}
  =\bigl(\rho_{ij},(\rho u)_{ij},(\rho v)_{ij},E_{ij}\bigr),
\end{equation}
where $E$ is the total energy per unit volume.
Letting $q$ denote any component of $\mathbf{U}$ and $\mathbf{F}(\mathbf{U}), \mathbf{G}(\mathbf{U})$ denote horizontal and vertical fluxes, the solver imposes open boundaries on all four sides (\coderef{E}{_spatial_rhs!}{414--419, 436--441}) and solves a local nonlinear Riemann problem at each cell face~\cite{hpde2009toro}.

Face states at $i\pm\tfrac12$ are reconstructed using the monotonized-central (MC) limiter with half-cell extrapolation (\coderef{E}{_x_reconstruction}{389--397}).
For three successive cell values $q_-$, $q_0$, and $q_+$, the solver forms (\coderef{E}{_mc_slope}{167--177})
\begin{equation}
  \Delta_-=q_0-q_-,
  \qquad
  \Delta_+=q_+-q_0,
\end{equation}
and computes the limited slope
\begin{equation}
  s=
  \begin{cases}
    0, & \Delta_-\Delta_+<0,\\[0.4em]
    \sgn(\Delta_-)
    \min\left(2|\Delta_-|,2|\Delta_+|,
    \tfrac12|\Delta_-+\Delta_+|\right), & \text{otherwise},
  \end{cases}
\end{equation}
giving
\begin{equation}
  q_{i+1/2}=q_i+\frac12s_i,
  \qquad
  q_{i-1/2}=q_i-\frac12s_i,
\end{equation}
which is second order where the solution is smooth.

The solver treats the $x$ and $y$ directions independently and evaluates HLLC fluxes~\cite{hpde2009toro} (\coderef{E}{_hllc_x}{205--295}), falling back to HLL whenever a reconstructed face state is unphysical (\coderef{E}{_hlle_combine}{181--203}).
The semidiscrete spatial operator is (\coderef{E}{_spatial_rhs!}{457--461})
\begin{equation}
  L(\vect{U})_{ij}
  =-\frac{\vect{F}_{i+1/2,j}-\vect{F}_{i-1/2,j}}{\Delta x}
   -\frac{\vect{G}_{i,j+1/2}-\vect{G}_{i,j-1/2}}{\Delta y}.
\end{equation}
Conserved variables are advanced with the second-order two-stage SSP-RK2 integrator (\coderef{E}{rollout}{609--623}):
\begin{align}
  \vect{U}^{(1)}&=\vect{U}^n+\Delta t\,L(\vect{U}^n),\\
  \vect{U}^{n+1}&=\frac12\vect{U}^n
  +\frac12\left(\vect{U}^{(1)}+\Delta t\,L(\vect{U}^{(1)})\right).
\end{align}

\subsection{Generated solution for \dsShearFlow{}}

\begin{figure}[htbp]
\centering
\includegraphics[width=\textwidth]{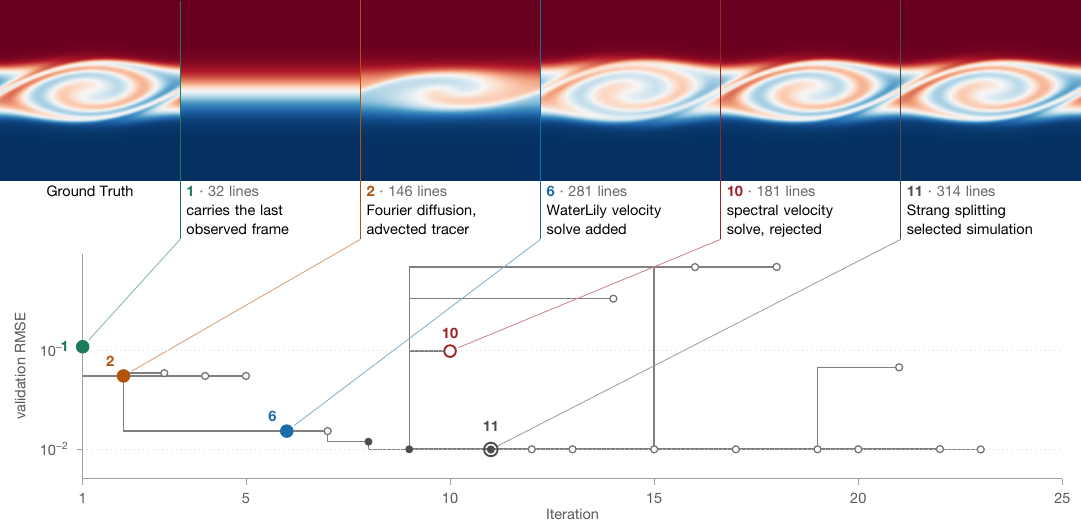}
\caption{The \method{} search that produced the \dsShearFlow{} solver reviewed in this section (program version 11).}
\label{fig:app-physics-tree-shear-flow}
\end{figure}

The \dsShearFlow{} dataset of The Well~\cite{ohana2024thewell} simulates two-dimensional periodic incompressible shear flow with adjacent fluid layers moving at different velocities.
The governing equations couple incompressible Navier--Stokes flow to an advection--diffusion equation for a passive tracer; stored fields are tracer, pressure, and velocity, while the Reynolds number, Schmidt number, and initial shear profile vary across trajectories.
We inspect version 11 from the search in \autoref{fig:app-physics-tree-shear-flow}.
The Julia program advances velocity and pressure with the external solver WaterLily.jl~\cite{weymouth2025waterlily} and updates the passive tracer via Strang splitting of spectral diffusion (FFTW) and BFECC semi-Lagrangian advection (\coderef{S}{rollout}{282--307}).

\subsubsection{Coupled velocity and tracer systems}

The dynamical variables are velocity $\vect{u}=(u,v)$ and passive-tracer concentration $s$, governed by
\begin{align}
  \pd{\vect{u}}{t}
  =-\vect{u}\cdot\grad\vect{u}
    +\nu\grad^2\vect{u}-\grad P,
  \quad
  \pd{s}{t}+\vect{u}\cdot\grad s=D\grad^2s,
\end{align}
where $\nu$ is kinematic viscosity, $D$ is tracer diffusivity, and pressure $P$ enforces $\grad\cdot\vect{u}=0$.
Velocity drives tracer transport, while the tracer has no feedback onto velocity.

Because the dataset stores $u$, $v$, and $P$ at cell centers $(i,j)$, the program interpolates velocities to cell faces before invoking WaterLily.jl~\cite{weymouth2025waterlily} (\coderef{S}{_make_waterlily_flow}{131--170}):
\begin{equation}
  u_{i-1/2,j}=\frac{u_{ij}+u_{i-1,j}}{2},
  \qquad
  v_{i,j-1/2}=\frac{v_{ij}+v_{i,j-1}}{2}.
\end{equation}
WaterLily.jl enforces periodic boundary conditions and advances velocity and pressure by $\Delta t$, after which face velocities are averaged back to cell centers (\coderef{S}{_extract_waterlily!}{188--203}):
\begin{equation}
  u_{ij}=\frac{u_{i-1/2,j}+u_{i+1/2,j}}{2},
  \qquad
  v_{ij}=\frac{v_{i,j-1/2}+v_{i,j+1/2}}{2}.
\end{equation}

The tracer is then advanced over $\Delta t$ by applying advection $\mathcal{A}(\Delta t)$ and diffusion $\mathcal{D}(\Delta t)$ through second-order Strang splitting (\coderef{S}{rollout}{291--295}):
\begin{equation}
  s^{n+1}\approx \mathcal{D}(\Delta t/2)\,\mathcal{A}(\Delta t)\,\mathcal{D}(\Delta t/2)\,s^n.
\end{equation}

\subsubsection{Diffusion}

The solver expands the tracer field in Fourier modes (\coderef{S}{_squared_wavenumbers}{101--114}),
\begin{equation}
  s(x,y,t)=\sum_{m,n}\widehat s_{mn}(t)
  e^{\mathrm{i}(k_{x,m}x+k_{y,n}y)},
  \qquad
  k_{x,m}=\frac{2\pi m}{L_x},
  \quad
  k_{y,n}=\frac{2\pi n}{L_y},
\end{equation}
where $L_x$ and $L_y$ are the physical domain dimensions, and applies exact spectral diffusion (\coderef{S}{_diffuse_periodic!}{116--124}):
\begin{equation}
  \mathcal{D}(\Delta t)s=\mathcal{F}^{-1}
  \left[e^{-D\Delta t|\vect{k}|^2}\mathcal{F}(s)\right],
\end{equation}
with $\mathcal{F}$ denoting the two-dimensional Fourier transform.

\subsubsection{Advection and BFECC}

To advect the tracer, the solver forms the temporal midpoint velocity (\coderef{S}{rollout}{286--287}),
\begin{equation}
  \overline{\vect{u}}=\frac{\vect{u}^{n}+\vect{u}^{n+1}}{2},
\end{equation}
and locates the departure point $\vect{x}_d$ for each grid location $\vect{x}_{ij}$ by midpoint characteristic tracing (\coderef{S}{_advect_tracer!}{45--62}):
\begin{align}
  \vect{x}_m&=\vect{x}_{ij}-\frac{\Delta t}{2}
  \overline{\vect{u}}(\vect{x}_{ij}),\\
  \vect{x}_d&=\vect{x}_{ij}-\Delta t\,\overline{\vect{u}}(\vect{x}_m).
\end{align}
Because plain semi-Lagrangian interpolation $s(\vect{x}_{ij},t+\Delta t)=s(\vect{x}_d,t)$ introduces numerical diffusion, the solver applies Back and Forth Error Compensation and Correction (BFECC)~\cite{dupont2003bfecc}.
Writing $\mathcal{T}_h$ for semi-Lagrangian interpolation over step $h$, the corrected update is (\coderef{S}{_advect_tracer_bfecc!}{91--99})
\begin{equation}
  \mathcal{A}(\Delta t)s=\mathcal{T}_{\Delta t}\left[s+\frac12\left(s-\mathcal{T}_{-\Delta t}\mathcal{T}_{\Delta t}s\right)\right].
\end{equation}
Finally, the program clamps tracer values to prevent overshoots and adds a uniform offset to conserve mean concentration (\coderef{S}{rollout}{297--298}).

\subsection{Assessment of the inspected solvers}

Each audited program implements a recognizable numerical solver for its target system: a MUSCL-type finite-volume acoustic solver with material-aware slopes and reflecting/open boundaries, a shock-capturing HLLC/HLL compressible Euler solver with MC limiting and SSP-RK2 integration, and a WaterLily.jl incompressible-flow solver coupled to Strang-split spectral diffusion and BFECC tracer advection.
Linking executable lines directly to governing equations and discretization choices confirms that the observed rollout accuracy reflects coherent numerical modeling.
This audit does not prove equivalence to the original data generators or guarantee accuracy and stability outside the evaluated regimes.

These accounts were obtained through manual code inspection after search completed; numerical scores alone do not supply this interpretation, and \method{} does not automatically generate a verified mathematical summary of its output.
Pairing each candidate with an automated account of its governing equations, boundary conditions, and numerical scheme tied to source lines would simplify human review while keeping execution and expert verification as the final checks.

\section{Non-canonical physical processes}
\label{app:noncanonical-datasets}

These three constructed datasets test whether \method{} can revise familiar physical models when standard equations fail to explain observations (\autoref{sec:learning-unseen-physics}).
Each system alters a specific relation between spatial patterns and their temporal evolution, and both the generating equations and source programs were withheld from \method{}.
Agents received the observed fields together with a written description specifying the grid, sampling interval, periodicity, first-order Markovian dynamics, and the per-trajectory disclosed parameter identified below.
The description also provided qualitative cues about the observed behavior, such as which length scales grow or decay and, for \dsNonEuclidean{}, a direction-dependent response.
Subsections below define the three hidden generators, and \autoref{app:noncanonical-programs} analyzes the twelve programs selected across searches.

All three systems evolve on a periodic two-dimensional domain in which patterns leaving one boundary re-enter on the opposite side.
Their transport terms are expressed through spatial Fourier modes, where wavevector $\boldsymbol{k}$ specifies a mode's direction and spatial frequency (larger $|\boldsymbol{k}|$ corresponds to shorter wavelengths) and a hat denotes Fourier amplitude.
The Laplacian $\Delta$ measures local curvature, so ordinary diffusion damps a mode at a rate proportional to $|\boldsymbol{k}|^2$; each constructed system departs from that quadratic law.

\subsection{\dsFracDisp{}}

\begin{figure*}[t]
\centering
\includegraphics[width=\textwidth]{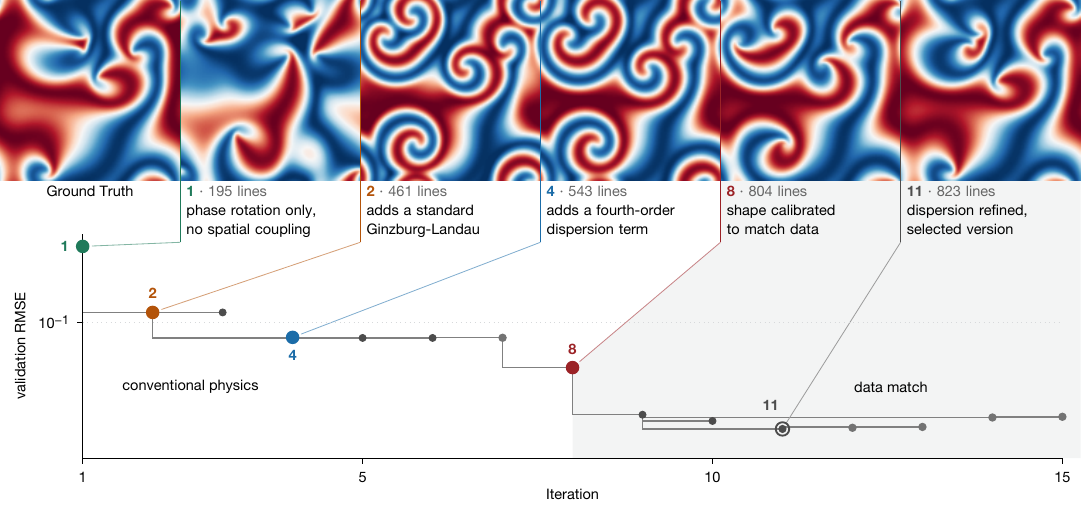}
\caption{\method{} program search on \dsFracDisp{}, whose hidden generator is a complex Ginzburg--Landau equation with a fractional-order spatial operator. \method{} identifies the Ginzburg--Landau family by iteration 2 and tests a fourth-order dispersion branch at iteration 4. Through iteration 7, candidates use standard integer-order operators. At iteration 8, \method{} replaces fixed dispersion with a fitted spectral operator, lowering validation RMSE and guiding subsequent refinements.}
\label{fig:fractional-search}
\end{figure*}

\dsFracDisp{} alters how damping and oscillation frequency scale with pattern wavelength.
The state is a complex field $A(x,y,t)$ whose real and imaginary parts are the two observed channels, encoding local oscillation amplitude and phase (with $\mathrm{i}^2=-1$).
The field evolves according to
\begin{equation}
  \partial_t A
  = A - (1+\mathrm{i}c_3)|A|^2A
    - (1+\mathrm{i}c_1)(-\Delta)^{\alpha/2}A,
  \qquad \alpha=1.4,\quad c_1=1.5 .
  \label{eq:fractional-order-dispersion}
\end{equation}
The linear term drives growth of small-amplitude oscillations, the cubic term saturates amplitude and shifts phase, and the final term couples spatial locations through its Fourier-space action:
\begin{equation}
  \widehat{(-\Delta)^{\alpha/2}A}(\boldsymbol{k})
  = |\boldsymbol{k}|^\alpha\widehat A(\boldsymbol{k}).
\end{equation}
Setting $\alpha=2$ recovers the standard complex Ginzburg--Landau equation with squared-wavenumber coupling.
Here $\alpha=1.4$ modifies the relative damping and phase speed across spatial scales, while $c_1$ sets the dispersive imaginary part.
The coefficient $c_3\in[-0.25,0.10]$ varies across trajectories and is disclosed; $\alpha$ and $c_1$ are hidden, requiring the search to infer the wavelength dependence from observations.

\subsection{\dsRegTransport{}}

\dsRegTransport{} pairs local reactions between two concentrations, $u$ and $v$, with an unstable-to-stable transport rule.
Ordinary diffusion smooths concentration peaks; here the leading transport term for $u$ has the opposite sign and amplifies broad variations, while a fourth-order term damps fine-scale structure to keep the system well-posed.
The two observed fields obey
\begin{align}
  \partial_t u
    &= a-(1+b)u+c_f R(u,v)+d_u(-\Delta)u-\kappa\Delta^2u, \\
  \partial_t v
    &= c_gbu-R(u,v)+d_v\Delta v,
  \qquad
  R(u,v)=\frac{u^2v}{1+qu^2},
  \label{eq:uphill-regularized-transport}
\end{align}
with $(a,d_u,\kappa,d_v,q,c_f,c_g)=(1,3.5,6,0.6,0.5,1.6,0.625)$.
The saturating reaction $R(u,v)$ couples local growth of $u$ to depletion of $v$, bounded by the denominator $1+qu^2$.
The parameter $b\in[4.2,4.9]$ varies across trajectories and is disclosed; all fixed coefficients and equation forms are hidden.

In Fourier space, transport contributes to the growth rate of a mode of $u$ as
\begin{equation}
  d_u|\boldsymbol{k}|^2-\kappa|\boldsymbol{k}|^4.
\end{equation}
The positive quadratic term dominates at long wavelengths and the negative fourth-order term dominates at short wavelengths, allowing intermediate-scale patterns to grow even when spatially uniform oscillations decay.

This separates the system sharply from a conventional two-species reaction--diffusion model.
Let $J$ be the Jacobian of the local reaction rates and $D$ the diagonal matrix of non-negative diffusion coefficients.
For an oscillatory pair of linear modes in a conventional model, the growth rate is
\begin{equation}
  \operatorname{Re}\lambda(\boldsymbol{k})
  = \tfrac12\bigl(\operatorname{tr}J
        -|\boldsymbol{k}|^2\operatorname{tr}D\bigr),
\end{equation}
which decreases monotonically with $|\boldsymbol{k}|$.
The constructed system instead exhibits a decaying uniform oscillation alongside a growing oscillatory mode at nonzero spatial frequency, a combination unattainable under non-negative Fickian diffusion.

\subsection{\dsNonEuclidean{}}

\dsNonEuclidean{} alters the angular geometry of spatial transport.
Under ordinary diffusion, contours of constant decay rate in wavevector space are circles (isotropic) or ellipses (anisotropic).
Here we prescribe a non-quadratic contour shape that cannot be matched by rotating coordinates or fitting a constant diffusion tensor.

Three observed concentrations, $u$, $v$, and $w$, evolve through coupled reactions in which $u$ drives production of $w$, $w$ suppresses $u$, and $u$ and $v$ interact through the saturating term $R$:
\begin{align}
  \partial_t u
    &= a-(1+b)u+c_fR(u,v)-e_ww+d_u\Delta_wu, \\
  \partial_t v
    &= c_gbu-R(u,v)+d_v\Delta_wv, \\
  \partial_t w
    &= g_wu-hw+d_w\Delta_ww,
  \qquad
  R(u,v)=\frac{u^2v}{1+qu^2}.
  \label{eq:non-euclidean-dynamics}
\end{align}
The operator $\Delta_w$ denotes the modified transport operator (the subscript indexes the operator and does not denote differentiation with respect to $w$), defined in Fourier space for any field $f$ by
\begin{equation}
  \widehat{\Delta_w f}(\boldsymbol{k})
  =-|\boldsymbol{k}|_w^2\widehat f(\boldsymbol{k}),\qquad
  |\boldsymbol{k}|_w
  =\left(
    |\boldsymbol{k}\!\cdot\!\boldsymbol{e}_1|^p+
    |\boldsymbol{k}\!\cdot\!\boldsymbol{e}_2|^p
   \right)^{1/p}.
  \label{eq:non-euclidean-metric}
\end{equation}
The orthonormal axes $\boldsymbol{e}_1$ and $\boldsymbol{e}_2$ are rotated by $\theta_w=0.5535$ radians relative to the grid, with exponent $p=2.8$, transport coefficients $(d_u,d_v,d_w)=(2,4,150)$, and fixed reaction parameters $(a,q,h,c_f,c_g,e_w,g_w)=(1,0.1,0.35,1.6,0.625,0.2,5)$.
Only the trajectory parameter $b\in[1.80,2.01]$ is disclosed.

At $p=2$, equal-decay contours of $|\boldsymbol{k}|_w^2$ are circles, and any constant anisotropic diffusion tensor yields ellipses.
At $p=2.8$, the contours are rotated superellipses with rounded square-like geometry that no quadratic form or linear coordinate transformation can reproduce exactly.

\subsection{Programs selected on the constructed systems}
\label{app:noncanonical-programs}

We inspected all twelve programs reported in \autoref{tab:compact-all-3} (four per dataset) and measured each program's linear response.
After running its \texttt{fit()} step, each program was advanced one step from a test window perturbed by a small-amplitude Fourier mode, and its response at that mode was compared against the hidden generator.
These effective exponents and transport strengths characterize the final selected programs and do not identify which diagnostics guided the agent during search.

On \dsFracDisp{}, all four programs include linear growth, cubic saturation, and the cubic frequency shift using the disclosed $c_3$; none raises $|\boldsymbol{k}|$ to a non-integer power directly.
The program selected in the search of \autoref{fig:fractional-search} approximates the fractional operator with a fitted rational function of $|\boldsymbol{k}|^2$, $-D|\boldsymbol{k}|^2+C|\boldsymbol{k}|^4/(\kappa^2+|\boldsymbol{k}|^2)$ with complex coefficients.
Across the growing band $|\boldsymbol{k}|\le 1$, its linear response matches the generator within 2.2\% (implying an effective exponent of 1.39), reverting to ordinary diffusion at shorter wavelengths.
A second program uses a rational function of the lattice Laplacian with an effective exponent of 1.72 over the growing band, while the remaining two retain ordinary $|\boldsymbol{k}|^2$ coupling.

On \dsRegTransport{}, two of the four programs recover anti-diffusion and fourth-order damping in $u$ with the generator's signs, attaining 52 to 78\% of its $|\boldsymbol{k}|^2$ coefficient and matching its least-damped wavelength; the other two include no transport at the pattern scale and extrapolate directly from observed frames.
None of the four recovers the saturating reaction $R(u,v)$.

On \dsNonEuclidean{}, all four programs combine fitted polynomial reactions with isotropic, elliptic, or fourth-order transport.
None reproduces the four-fold angular geometry of $|\boldsymbol{k}|_w^2$, and their transport rates reach at most 79\% of the generator's rate for $u$ and 3\% for $w$.

\section{Supplementary results}
\label{app:supplementary-results}

\subsection{\method{} search histories}

\begin{figure*}[tp]
\centering
\includegraphics[width=\textwidth]{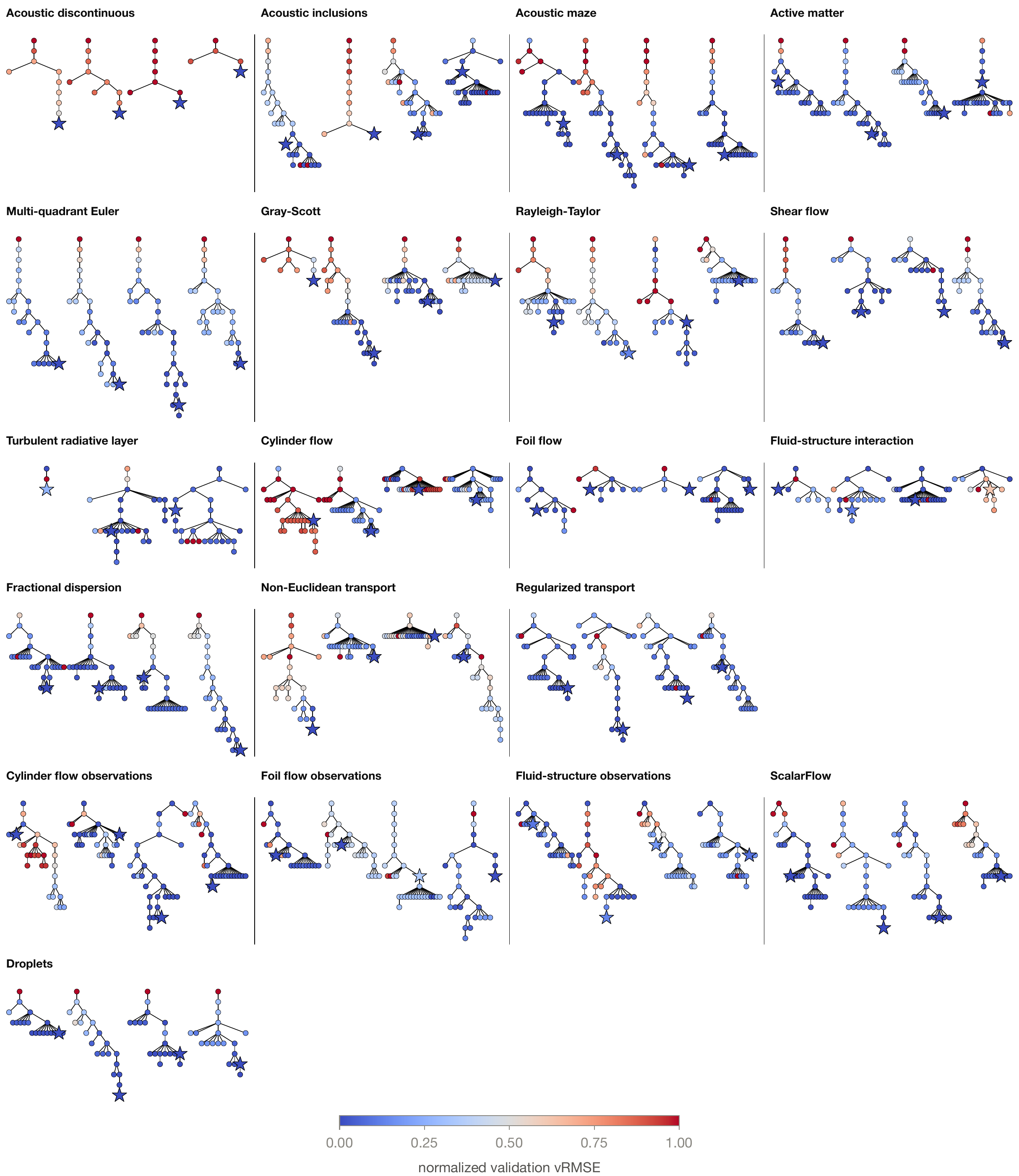}
\caption{Program search trees across all 20 datasets. Stars mark the candidate selected for reporting under the validation-error and eligibility rules in \autoref{app:impl-ablations}.}
\label{fig:parent-trees-extended}
\end{figure*}

\autoref{fig:parent-trees-extended} shows the program search trees produced by \method{} across all 20 datasets.
Each node represents an admitted program version and each directed edge links a version to its modified parent: chains show sequential refinement of one formulation, while branches show the search returning to an earlier candidate to pursue a different modeling or numerical direction.
The highlighted final selection (\autoref{app:impl-ablations}) need not be the last program created, because later executable revisions can increase validation error.
Comparing parent and child versions exposes whether a gain came from revising the physical equations, changing the numerical scheme, or updating parameter fitting.

Across datasets, the searches generate markedly different tree shapes, from deep linear refinements to wide multi-branch explorations.
Because parent selection integrates source code, multi-field error curves, and prior analyses (\autoref{sec:search-procedure}), coding agents adapt branching behavior to each problem's error profile.

\subsection{Physical analysis of the RealPDEBench observations}
\label{app:rpb-analysis}

The main comparison in \autoref{sec:learning-real-data} evaluates predictions pointwise.
For wake-shedding fluid flows such as RealPDEBench, pointwise error alone is incomplete: a trajectory whose vortices drift slightly out of phase incurs a large pointwise error, whereas a damped prediction that stops moving near the time-averaged flow can obtain a low pointwise error.
Indeed, the static persistence baseline approaches the lowest terminal vRMSE on two of these datasets (\autoref{tab:compact-all-3}).
We therefore evaluate flow statistics alongside pointwise accuracy on \dsCylinderReal{}, \dsFoilReal{}, and \dsFsiReal{} to test whether predicted wakes continue to fluctuate at realistic strength.

\paragraph{Metrics.}
Ranked comparisons use two metric families.
The \emph{pointwise} family compares predicted and measured fields at matching positions and times:
\begin{itemize}
\item \textbf{vRMSE} at prediction steps 32 and 256, as defined in \autoref{sec:methods}.
\item \textbf{Correlation duration}, the fraction of the rollout over which spatial correlation stays at or above 0.8 (\autoref{sec:methods}).
\item \textbf{fRMSE}, the RealPDEBench error of the space--time Fourier spectrum over the rollout~\cite{hu2025realpdebench}.
\end{itemize}
The \emph{statistics} family compares dynamical flow properties without requiring exact phase alignment at every instant:
\begin{itemize}
\item \textbf{FE}, the RealPDEBench error of the temporal spectrum of the spatially summed field.
\item \textbf{KE}, the RealPDEBench error of pixel-wise fluctuation kinetic energy.
\item \textbf{MVPE}, the RealPDEBench error of time-averaged velocity at wake probe positions behind the body.
\item \textbf{$K$}, the ratio of predicted to measured wake fluctuation kinetic energy, computed over both the full rollout and its final quarter (steps 193 to 256). A value of 1 matches the measurement; values near 0 indicate a wake that has stopped fluctuating.
\end{itemize}
Outside the two ranked families, we also report \textbf{temporal change}, the ratio of predicted to measured mean step-to-step change over the final quarter of the rollout (values near 0 indicate a frozen field).
For $K$ and temporal change, distance from measurement is reported as $|\log_{10}|$ of the ratio, so 0 is an exact match and 1 represents a tenfold discrepancy in either direction.

\paragraph{Procedure.}
All metrics are evaluated on 256-step rollouts from the 16 test initial conditions of each dataset (48 initial conditions in total).
For each method, initial condition, and metric, we take the median across repetitions, rank methods per initial condition and metric (rank 1 closest to measurement), average ranks within each family, and re-rank per initial condition.
Diverging rollouts rank last on every metric.
Mean ranks are compared using a Friedman test followed by the Nemenyi critical difference at $\alpha = 0.05$.

\begin{figure}[tbp]
\centering
\includegraphics[width=\textwidth]{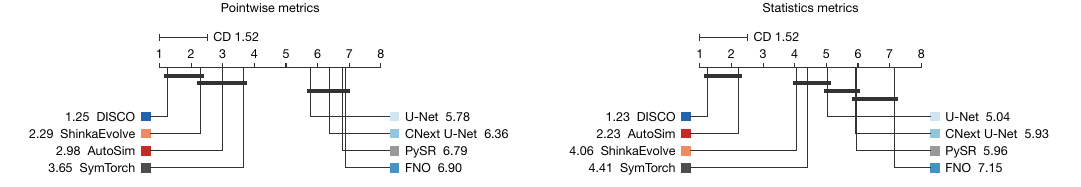}
\caption{Mean ranks of the eight methods on the three RealPDEBench observation datasets for pointwise and statistics metrics.
Rank 1 is closest to measurement; horizontal bars join methods separated by less than the critical difference (CD) over 48 test initial conditions.
\method{} groups with ShinkaEvolve and SymTorch behind DISCO on pointwise metrics, and groups with DISCO on statistics metrics.
Friedman test: $\chi^2 = 280.8$ (pointwise) and $221.6$ (statistics), 7 degrees of freedom, 48 initial conditions as blocks.}
\label{fig:rpb-cd}
\end{figure}

\begin{figure}[tbp]
\centering
\includegraphics[width=\textwidth]{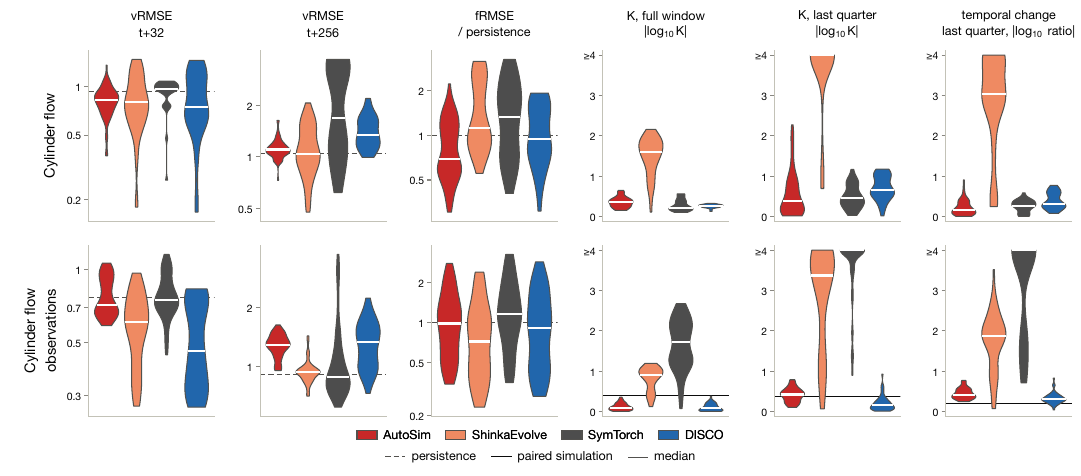}
\caption{Distance to data for \method{}, ShinkaEvolve, SymTorch, and DISCO on \dsCylinderSim{} (top) and \dsCylinderReal{} (bottom) across pointwise and flow-statistics metrics.
Lower is closer to data in every panel.
On observations, ShinkaEvolve and SymTorch achieve the lowest vRMSE at step 256 while losing most wake fluctuation energy by the final quarter.
Long-horizon vRMSE alone does not guarantee physical flow motion, motivating multi-metric evaluation in \method{}.}
\label{fig:rpb-violins}
\end{figure}

\paragraph{Results.}
\autoref{fig:rpb-cd} shows that the two families reorder the methods.
DISCO achieves the best mean rank in both families (1.25 pointwise, 1.23 statistics).
On pointwise metrics, ShinkaEvolve ranks second (2.29) and \method{} third (2.98); on statistics metrics they swap places, with \method{} second (2.23, within the critical difference of DISCO) while ShinkaEvolve drops to 4.06 alongside SymTorch and U-Net.
The 48 initial conditions come from 44 distinct recordings; blocking by recording preserves these groupings ($\chi^2 = 257.5$ and $205.7$, critical difference 1.58).
Within any single dataset, 16 initial conditions do not separate DISCO from \method{} in either family.

\autoref{fig:rpb-violins} illustrates this trade-off on cylinder flow.
On \dsCylinderReal{}, ShinkaEvolve and SymTorch attain the lowest step-256 vRMSE, close to persistence, because their wakes nearly stop moving by the final quarter: ShinkaEvolve's median temporal change falls to 1.4\% of measurement on \dsCylinderReal{}, 0.6\% on \dsFoilReal{}, and 0.4\% on \dsFsiReal{}.
Holding near the mean field keeps pointwise error small without sustaining vortex shedding.
In contrast, \method{} and DISCO preserve wake fluctuations over the full rollout, with final-quarter median temporal change of 40\%, 16\%, and 15\% of measurement for \method{} and 49\%, 37\%, and 73\% for DISCO.
On \dsCylinderReal{}, both methods match full-rollout wake fluctuation energy more closely than the paired RealPDEBench simulation.

\subsection{Comparison results}
\label{sec:comparison-results}

\autoref{tab:compact-all-1} through \autoref{tab:compact-all-3} report correlation duration and vRMSE across horizons for all 20 datasets and eight methods, complementing the autoregressive rollout curves in \autoref{fig:all-rmse-a}.
Median vRMSE for \method{} beats persistence on 16, 15, 17, and 13 of the 20 datasets at $t{+}4$, $t{+}16$, $t{+}32$, and the terminal horizon, respectively.

\begin{table}[tbp]
\centering
\caption{Correlation duration at or above $\tau = 0.8$ and vRMSE at $t{+}4$, $t{+}16$, $t{+}32$, and the terminal prediction horizon per dataset across all methods. Correlation duration is the fraction of each dataset's rollout horizon over which spatial correlation remains at or above 0.8; higher is better. Persistence is an unranked control; the best learned value in each row is bold.
Terminal horizons $t{+}\mathrm{max}$ are 96 steps for \dsAcousticDisc{} and \dsAcousticInclusions{}, 196 for \dsAcousticMaze{}, 75 for \dsActiveMatter{}, 180 for \dsGrayScott{}, 113 for \dsRayleighTaylor{}, and 190 for \dsShearFlow{}.
A dash indicates that all repetitions diverged or terminated before that step.
\autoref{app:dataset-details} describes how diverging rollouts are clamped before scoring.}
\label{tab:compact-all-1}
\setbox0=\hbox{{\footnotesize
\setlength{\tabcolsep}{3pt}
\begin{tabular}{lccccccccc}
\toprule
 & \multicolumn{2}{c}{programmatic regr.} & \multicolumn{2}{c}{symbolic regr.} & \multicolumn{4}{c}{neural} & control \\
\cmidrule(lr){2-3}\cmidrule(lr){4-5}\cmidrule(lr){6-9}\cmidrule(lr){10-10}
 & \method{} & ShinkaEvolve & SymTorch & PySR & DISCO & FNO & CNext U-Net & U-Net & Persistence \\
\midrule
\multicolumn{10}{l}{\dsAcousticDisc{}} \\
corr.~dur.~$\uparrow$ & \textbf{1.000} & 0.190 & 0.021 & 0.000 & 0.038 & 0.046 & 0.448 & 0.040 & 0.017 \\
vRMSE~$t{+}4$~$\downarrow$ & \textbf{1.71e-07} & 0.194 & 0.921 & 1.4 & 0.659 & 1.05 & 0.121 & 1.31 & 1.08 \\
vRMSE~$t{+}16$~$\downarrow$ & \textbf{4.68e-07} & 0.512 & 1.02 & 16.6 & 1.32 & 2.98 & 0.315 & 1.91 & 1.39 \\
vRMSE~$t{+}32$~$\downarrow$ & \textbf{8.82e-07} & 0.906 & 1.05 & 27.1 & 1.55 & 5.07 & 0.546 & 1.74 & 1.51 \\
vRMSE~$t{+}\mathrm{max}$~$\downarrow$ & \textbf{2.6e-06} & 21 & 1.12 & \na & 4.18 & 19.1 & 1.82 & 1.82 & 1.86 \\
\midrule
\multicolumn{10}{l}{\dsAcousticInclusions{}} \\
corr.~dur.~$\uparrow$ & \textbf{0.551} & 0.118 & 0.013 & 0.004 & 0.039 & 0.005 & 0.000 & 0.000 & 0.018 \\
vRMSE~$t{+}4$~$\downarrow$ & \textbf{0.176} & 0.24 & 1.25 & 1.21 & 0.706 & 0.988 & 1 & 1.23 & 1.05 \\
vRMSE~$t{+}16$~$\downarrow$ & \textbf{0.516} & 0.848 & 4.08 & 16.4 & 1.37 & 1.11 & 1.11 & 1.22 & 1.38 \\
vRMSE~$t{+}32$~$\downarrow$ & \textbf{0.717} & 1.12 & 13.1 & 27.4 & 1.64 & 1.18 & 1.18 & 1.25 & 1.49 \\
vRMSE~$t{+}\mathrm{max}$~$\downarrow$ & \textbf{0.934} & 1.34 & 55.3 & 47.1 & 14.6 & 1.61 & 1.35 & 1.5 & 1.97 \\
\midrule
\multicolumn{10}{l}{\dsAcousticMaze{}} \\
corr.~dur.~$\uparrow$ & \textbf{0.729} & 0.000 & 0.000 & 0.000 & 0.000 & 0.004 & 0.047 & 0.007 & 0.000 \\
vRMSE~$t{+}4$~$\downarrow$ & \textbf{0.115} & 0.985 & 0.992 & 2.56 & 0.72 & 1.01 & 0.414 & 1.39 & 1.55 \\
vRMSE~$t{+}16$~$\downarrow$ & \textbf{0.195} & 1.01 & 1 & 29.1 & 1.76 & 3.49 & 1.06 & 3.44 & 1.49 \\
vRMSE~$t{+}32$~$\downarrow$ & \textbf{0.253} & 1.02 & 1 & 27.2 & 23.7 & 7.2 & 3.99 & 3.91 & 1.55 \\
vRMSE~$t{+}\mathrm{max}$~$\downarrow$ & \textbf{0.902} & 1 & 1 & \na & \na & 80.7 & 8.19 & 5.24 & 1.76 \\
\midrule
\multicolumn{10}{l}{\dsActiveMatter{}} \\
corr.~dur.~$\uparrow$ & \textbf{0.115} & 0.043 & 0.035 & 0.000 & 0.043 & 0.052 & 0.065 & 0.042 & 0.038 \\
vRMSE~$t{+}4$~$\downarrow$ & \textbf{0.464} & 0.929 & 0.926 & 2.67 & 0.972 & 0.81 & 0.558 & 1.09 & 1.05 \\
vRMSE~$t{+}16$~$\downarrow$ & 1.12 & 1.51 & \textbf{0.999} & 4.58 & 1.66 & 1.73 & 1.53 & 1.67 & 1.63 \\
vRMSE~$t{+}32$~$\downarrow$ & 1.41 & 1.78 & \textbf{0.979} & \na & 2.13 & 1.82 & 1.69 & 1.62 & 1.87 \\
vRMSE~$t{+}\mathrm{max}$~$\downarrow$ & \textbf{1.4} & 2 & 2.57 & \na & 5.14 & 1.94 & 1.82 & 1.79 & 2.43 \\
\midrule
\multicolumn{10}{l}{\dsGrayScott{}} \\
corr.~dur.~$\uparrow$ & \textbf{1.000} & \textbf{1.000} & 0.080 & 0.311 & 0.242 & 0.072 & 0.176 & 0.031 & 0.629 \\
vRMSE~$t{+}4$~$\downarrow$ & \textbf{0.000324} & 0.00134 & 0.127 & 0.106 & 0.0806 & 0.18 & 0.0594 & 0.547 & 0.0984 \\
vRMSE~$t{+}16$~$\downarrow$ & \textbf{0.000369} & 0.00129 & 0.645 & 0.343 & 0.344 & 1.71 & 0.407 & 1.81 & 0.309 \\
vRMSE~$t{+}32$~$\downarrow$ & \textbf{0.000424} & 0.0013 & 1.47 & 0.581 & 0.821 & 1.56 & 0.754 & 2 & 0.455 \\
vRMSE~$t{+}\mathrm{max}$~$\downarrow$ & \textbf{0.000486} & 0.00131 & 2.09 & 1.29 & 4.79 & 2.25 & 1.61 & 1.78 & 0.772 \\
\midrule
\multicolumn{10}{l}{\dsRayleighTaylor{}} \\
corr.~dur.~$\uparrow$ & \textbf{0.265} & 0.217 & 0.115 & 0.177 & 0.146 & 0.000 & 0.000 & 0.000 & 0.186 \\
vRMSE~$t{+}4$~$\downarrow$ & 0.0496 & 0.0412 & 0.291 & 0.0511 & \textbf{0.0385} & 11.5 & 2.82 & 19.1 & 0.051 \\
vRMSE~$t{+}16$~$\downarrow$ & \textbf{0.312} & 0.342 & 1.36 & 0.415 & 0.357 & 35.5 & 41.2 & 39.8 & 0.415 \\
vRMSE~$t{+}32$~$\downarrow$ & \textbf{0.729} & 0.793 & 1 & 0.812 & 0.833 & 12.9 & 25.1 & 9.32 & 0.812 \\
vRMSE~$t{+}\mathrm{max}$~$\downarrow$ & 1.25 & \textbf{1.24} & 1.68 & \textbf{1.24} & 13.1 & 4.63 & 5.65 & 2.49 & 1.24 \\
\midrule
\multicolumn{10}{l}{\dsShearFlow{}} \\
corr.~dur.~$\uparrow$ & 0.802 & \textbf{0.826} & 0.492 & 0.000 & 0.123 & 0.104 & 0.061 & 0.016 & 0.491 \\
vRMSE~$t{+}4$~$\downarrow$ & 0.00327 & \textbf{0.00261} & 0.358 & 0.415 & 0.31 & 0.184 & 0.223 & 1.17 & 0.384 \\
vRMSE~$t{+}16$~$\downarrow$ & \textbf{0.0103} & 0.0118 & 0.788 & 4.26 & 0.688 & 1.15 & 1.51 & 3.6 & 0.776 \\
vRMSE~$t{+}32$~$\downarrow$ & 0.0281 & \textbf{0.0278} & 1.37 & 6.41 & 1.35 & 4.6 & 5.03 & 5.63 & 1.25 \\
vRMSE~$t{+}\mathrm{max}$~$\downarrow$ & 0.832 & \textbf{0.694} & 1.78 & 0.795 & 7.37 & 4.54 & 3.52 & 3.56 & 0.891 \\
\bottomrule
\end{tabular}}}%
\typeout{[compact] compact_all_1: wd=\the\wd0 ht=\the\ht0 dp=\the\dp0 linewidth=\the\linewidth textheight=\the\textheight}%
\ifdim\wd0>\linewidth \resizebox{\linewidth}{!}{\box0}\else \box0\relax\fi

\end{table}

\begin{table}[tbp]
\centering
\caption{Correlation duration and vRMSE for the 5 established simulation datasets not included in \autoref{tab:compact-all-1}. Columns, definitions, bolding, and notes follow \autoref{tab:compact-all-1}. Terminal horizons are 90 steps for \dsTRL{} and 95 for \dsEulerOpenBC{}.}
\label{tab:compact-all-2}
\setbox0=\hbox{{\footnotesize
\setlength{\tabcolsep}{3pt}
\begin{tabular}{lccccccccc}
\toprule
 & \multicolumn{2}{c}{programmatic regr.} & \multicolumn{2}{c}{symbolic regr.} & \multicolumn{4}{c}{neural} & control \\
\cmidrule(lr){2-3}\cmidrule(lr){4-5}\cmidrule(lr){6-9}\cmidrule(lr){10-10}
 & \method{} & ShinkaEvolve & SymTorch & PySR & DISCO & FNO & CNext U-Net & U-Net & Persistence \\
\midrule
\multicolumn{10}{l}{\dsTRL{}} \\
corr.~dur.~$\uparrow$ & 0.001 & 0.019 & 0.004 & 0.000 & 0.017 & 0.019 & \textbf{0.024} & 0.001 & 0.001 \\
vRMSE~$t{+}4$~$\downarrow$ & 0.942 & 0.596 & 0.719 & 11.3 & 0.717 & \textbf{0.492} & 0.56 & 6.25 & 0.782 \\
vRMSE~$t{+}16$~$\downarrow$ & 1.02 & 1.24 & 0.923 & 2.68 & 3.51 & \textbf{0.769} & 1.06 & 3.16 & 0.938 \\
vRMSE~$t{+}32$~$\downarrow$ & \textbf{1.16} & 6.64 & 1.44 & \na & 15.1 & 1.3 & 1.3 & 3.23 & 1.15 \\
vRMSE~$t{+}\mathrm{max}$~$\downarrow$ & 1.14 & 14.4 & \textbf{1} & \na & 21 & 5.23 & 2.65 & 2.46 & 1.15 \\
\midrule
\multicolumn{10}{l}{\dsEulerOpenBC{}} \\
corr.~dur.~$\uparrow$ & \textbf{1.000} & 0.068 & 0.029 & 0.029 & 0.068 & 0.071 & 0.045 & 0.008 & 0.037 \\
vRMSE~$t{+}4$~$\downarrow$ & \textbf{0.00557} & 0.481 & 0.642 & 0.87 & 0.466 & 0.429 & 0.591 & 1.47 & 0.627 \\
vRMSE~$t{+}16$~$\downarrow$ & \textbf{0.0312} & 0.959 & 1.07 & 1.67 & 1.02 & 1.23 & 1.27 & 1.67 & 1.17 \\
vRMSE~$t{+}32$~$\downarrow$ & \textbf{0.0595} & 1.24 & 1.33 & 2.72 & 1.44 & 2.47 & 2.15 & 2.02 & 1.54 \\
vRMSE~$t{+}\mathrm{max}$~$\downarrow$ & \textbf{0.218} & 2.83 & 2.64 & 9.96 & 7.58 & 14.7 & 11.2 & 6.42 & 4.19 \\
\midrule
\multicolumn{10}{l}{\dsCylinderSim{}} \\
corr.~dur.~$\uparrow$ & 0.090 & 0.117 & 0.069 & 0.000 & 0.114 & \textbf{0.199} & 0.111 & 0.030 & 0.073 \\
vRMSE~$t{+}4$~$\downarrow$ & 0.137 & \textbf{0.0315} & 0.0767 & 0.117 & 0.135 & 0.0499 & 0.0392 & 0.8 & 0.177 \\
vRMSE~$t{+}16$~$\downarrow$ & 0.493 & 0.362 & 0.532 & 0.457 & 0.497 & \textbf{0.177} & 0.263 & 2.33 & 0.617 \\
vRMSE~$t{+}32$~$\downarrow$ & 0.83 & 0.831 & 1.18 & 1.2 & 0.846 & \textbf{0.49} & 1.03 & 3.01 & 1.02 \\
vRMSE~$t{+}256$~$\downarrow$ & \textbf{1.11} & 1.21 & 4.13 & \na & 1.54 & 6.21 & 4.62 & 3.1 & 1.05 \\
\midrule
\multicolumn{10}{l}{\dsFoilSim{}} \\
corr.~dur.~$\uparrow$ & 0.660 & 0.238 & \textbf{0.833} & 0.000 & 0.447 & 0.063 & 0.050 & 0.011 & 0.976 \\
vRMSE~$t{+}4$~$\downarrow$ & 0.0616 & 0.0827 & 0.155 & 0.15 & \textbf{0.0547} & 0.385 & 0.142 & 1.86 & 0.173 \\
vRMSE~$t{+}16$~$\downarrow$ & 0.26 & 0.381 & 0.476 & 0.478 & \textbf{0.161} & 2.04 & 1.44 & 4.47 & 0.428 \\
vRMSE~$t{+}32$~$\downarrow$ & 0.451 & 0.595 & 0.652 & 0.763 & \textbf{0.253} & 5.13 & 4.43 & 4.61 & 0.518 \\
vRMSE~$t{+}256$~$\downarrow$ & 0.801 & \textbf{0.695} & 1.01 & \na & 13.8 & 12.3 & 7.44 & 4.12 & 0.459 \\
\midrule
\multicolumn{10}{l}{\dsFsiSim{}} \\
corr.~dur.~$\uparrow$ & 0.118 & 0.221 & 0.070 & 0.124 & \textbf{0.381} & 0.114 & 0.147 & 0.021 & 0.128 \\
vRMSE~$t{+}4$~$\downarrow$ & 0.103 & \textbf{0.0291} & 0.0765 & 0.114 & 0.0297 & 0.0751 & 0.0361 & 0.685 & 0.131 \\
vRMSE~$t{+}16$~$\downarrow$ & 0.443 & 0.199 & 0.365 & 0.388 & \textbf{0.106} & 0.519 & 0.199 & 2.22 & 0.431 \\
vRMSE~$t{+}32$~$\downarrow$ & 0.687 & 0.414 & 0.634 & 0.645 & \textbf{0.197} & 1.3 & 0.55 & 2.82 & 0.69 \\
vRMSE~$t{+}256$~$\downarrow$ & 1.57 & 3.73 & \textbf{1.16} & 4.53 & 8.11 & 3.49 & 3.99 & 2.97 & 1.32 \\
\bottomrule
\end{tabular}}}%
\typeout{[compact] compact_all_2: wd=\the\wd0 ht=\the\ht0 dp=\the\dp0 linewidth=\the\linewidth textheight=\the\textheight}%
\ifdim\wd0>\linewidth \resizebox{\linewidth}{!}{\box0}\else \box0\relax\fi

\end{table}

\begin{table}[tbp]
\centering
\caption{Correlation duration and vRMSE for the three constructed and five observational datasets. Columns, definitions, bolding, and notes follow \autoref{tab:compact-all-1}. Terminal horizons are 95 steps for the three constructed systems, 144 for \dsScalarflow{}, and 114 for \dsDroplets{}.}
\label{tab:compact-all-3}
\setbox0=\hbox{{\footnotesize
\setlength{\tabcolsep}{3pt}
\begin{tabular}{lccccccccc}
\toprule
 & \multicolumn{2}{c}{programmatic regr.} & \multicolumn{2}{c}{symbolic regr.} & \multicolumn{4}{c}{neural} & control \\
\cmidrule(lr){2-3}\cmidrule(lr){4-5}\cmidrule(lr){6-9}\cmidrule(lr){10-10}
 & \method{} & ShinkaEvolve & SymTorch & PySR & DISCO & FNO & CNext U-Net & U-Net & Persistence \\
\midrule
\multicolumn{10}{l}{\dsFracDisp{}} \\
corr.~dur.~$\uparrow$ & \textbf{0.773} & 0.399 & 0.233 & 0.000 & 0.304 & 0.187 & 0.529 & 0.104 & 0.230 \\
vRMSE~$t{+}4$~$\downarrow$ & 0.0262 & \textbf{0.00756} & 0.143 & 0.0739 & 0.13 & 0.0961 & 0.019 & 0.244 & 0.157 \\
vRMSE~$t{+}16$~$\downarrow$ & 0.0941 & \textbf{0.0529} & 0.518 & 0.993 & 0.509 & 0.67 & 0.123 & 1.36 & 0.555 \\
vRMSE~$t{+}32$~$\downarrow$ & \textbf{0.224} & 0.412 & 0.868 & \na & 0.944 & 2.24 & 0.351 & 1.58 & 0.921 \\
vRMSE~$t{+}\mathrm{max}$~$\downarrow$ & \textbf{0.859} & 1.77 & 3.01 & \na & 1.79 & 2.01 & 1.16 & 1.48 & 1.37 \\
\midrule
\multicolumn{10}{l}{\dsRegTransport{}} \\
corr.~dur.~$\uparrow$ & 0.688 & 0.279 & 0.259 & 0.000 & \textbf{0.914} & 0.412 & 0.393 & 0.257 & 0.155 \\
vRMSE~$t{+}4$~$\downarrow$ & 0.0339 & \textbf{0.0117} & 0.118 & 0.0716 & 0.0335 & 0.0553 & 0.0369 & 0.207 & 0.172 \\
vRMSE~$t{+}16$~$\downarrow$ & 0.156 & 0.507 & 0.452 & 0.296 & \textbf{0.127} & 0.269 & 0.201 & 0.594 & 0.655 \\
vRMSE~$t{+}32$~$\downarrow$ & 0.36 & 2.3 & 0.859 & 0.607 & \textbf{0.253} & 0.903 & 0.537 & 1.05 & 1.18 \\
vRMSE~$t{+}\mathrm{max}$~$\downarrow$ & 0.962 & 5.61 & 1.85 & 1.3 & \textbf{0.772} & 4.26 & 1.06 & 1.93 & 1.84 \\
\midrule
\multicolumn{10}{l}{\dsNonEuclidean{}} \\
corr.~dur.~$\uparrow$ & 0.312 & 0.279 & 0.205 & 0.000 & \textbf{0.738} & 0.347 & 0.178 & 0.089 & 0.138 \\
vRMSE~$t{+}4$~$\downarrow$ & 0.0956 & \textbf{0.0211} & 0.0784 & 0.083 & 0.0464 & 0.0505 & 0.0512 & 0.279 & 0.19 \\
vRMSE~$t{+}16$~$\downarrow$ & 0.32 & 0.318 & 0.616 & 0.348 & \textbf{0.172} & 0.234 & 0.618 & 1.28 & 0.655 \\
vRMSE~$t{+}32$~$\downarrow$ & 0.761 & 2.33 & 1.37 & 0.745 & \textbf{0.357} & 0.686 & 3.33 & 2.19 & 1.03 \\
vRMSE~$t{+}\mathrm{max}$~$\downarrow$ & 1.88 & 5.81 & 2.6 & \na & \textbf{1.19} & 2.01 & 3.18 & 2.06 & 1.54 \\
\midrule
\multicolumn{10}{l}{\dsCylinderReal{}} \\
corr.~dur.~$\uparrow$ & 0.130 & 0.191 & 0.109 & 0.093 & \textbf{0.272} & 0.063 & 0.051 & 0.006 & 0.101 \\
vRMSE~$t{+}4$~$\downarrow$ & 0.378 & 0.154 & 0.164 & 0.167 & \textbf{0.137} & 0.309 & 0.157 & 3.14 & 0.184 \\
vRMSE~$t{+}16$~$\downarrow$ & 0.582 & 0.386 & 0.51 & 0.471 & \textbf{0.351} & 1.47 & 1.19 & 3.35 & 0.523 \\
vRMSE~$t{+}32$~$\downarrow$ & 0.78 & 0.58 & 0.783 & 0.75 & \textbf{0.522} & 4.07 & 4.17 & 3.08 & 0.768 \\
vRMSE~$t{+}256$~$\downarrow$ & 1.27 & \textbf{0.933} & 0.975 & 12.5 & 1.27 & 6.25 & 3.82 & 2.37 & 0.884 \\
\midrule
\multicolumn{10}{l}{\dsFoilReal{}} \\
corr.~dur.~$\uparrow$ & 0.023 & 0.043 & 0.034 & 0.048 & \textbf{0.110} & 0.024 & 0.012 & 0.001 & 0.036 \\
vRMSE~$t{+}4$~$\downarrow$ & 0.699 & 0.279 & 0.406 & 0.272 & \textbf{0.2} & 0.802 & 1.1 & 9.35 & 0.309 \\
vRMSE~$t{+}16$~$\downarrow$ & 1.06 & 0.668 & 1.16 & 0.691 & \textbf{0.46} & 2.96 & 4.28 & 12.1 & 0.739 \\
vRMSE~$t{+}32$~$\downarrow$ & 1.17 & 0.818 & 1.34 & 1.03 & \textbf{0.65} & 11.3 & 9.06 & 9.37 & 0.818 \\
vRMSE~$t{+}256$~$\downarrow$ & 1.63 & \textbf{0.808} & 5.04 & 12.6 & 1.32 & 14.6 & 18.1 & 8.06 & 0.808 \\
\midrule
\multicolumn{10}{l}{\dsFsiReal{}} \\
corr.~dur.~$\uparrow$ & 0.240 & 0.252 & 0.215 & 0.301 & \textbf{0.587} & 0.111 & 0.092 & 0.020 & 0.219 \\
vRMSE~$t{+}4$~$\downarrow$ & 0.124 & \textbf{0.052} & 0.0946 & 0.0711 & 0.0591 & 0.0978 & 0.0817 & 0.469 & 0.0821 \\
vRMSE~$t{+}16$~$\downarrow$ & 0.35 & 0.208 & 0.282 & 0.227 & \textbf{0.177} & 0.514 & 0.421 & 1.56 & 0.273 \\
vRMSE~$t{+}32$~$\downarrow$ & 0.435 & 0.411 & 0.443 & 0.366 & \textbf{0.281} & 1.55 & 1.34 & 1.59 & 0.443 \\
vRMSE~$t{+}256$~$\downarrow$ & 1.1 & 1.31 & 1.03 & 2.15 & \textbf{0.952} & 5.02 & 3.44 & 1.78 & 1.18 \\
\midrule
\multicolumn{10}{l}{\dsScalarflow{}} \\
corr.~dur.~$\uparrow$ & 0.051 & \textbf{0.190} & 0.026 & 0.021 & 0.062 & 0.095 & 0.139 & 0.014 & 0.021 \\
vRMSE~$t{+}4$~$\downarrow$ & 0.427 & 0.261 & 0.6 & 0.692 & 0.366 & 0.214 & \textbf{0.201} & 1.13 & 0.639 \\
vRMSE~$t{+}16$~$\downarrow$ & 0.776 & \textbf{0.564} & 0.919 & 2.44 & 0.765 & 0.817 & 0.583 & 1.99 & 0.919 \\
vRMSE~$t{+}32$~$\downarrow$ & 0.884 & \textbf{0.691} & 0.98 & 3.37 & 1.13 & 1.52 & 0.792 & 1.62 & 0.978 \\
vRMSE~$t{+}\mathrm{max}$~$\downarrow$ & 1.05 & \textbf{0.964} & 1.15 & 6.23 & 5.59 & 5.51 & 1.84 & 1.26 & 1.15 \\
\midrule
\multicolumn{10}{l}{\dsDroplets{}} \\
corr.~dur.~$\uparrow$ & 0.028 & \textbf{0.058} & 0.013 & 0.012 & 0.015 & 0.013 & 0.024 & 0.022 & 0.013 \\
vRMSE~$t{+}4$~$\downarrow$ & 0.649 & \textbf{0.564} & 0.89 & 0.911 & 0.919 & 0.916 & 0.696 & 0.859 & 0.989 \\
vRMSE~$t{+}16$~$\downarrow$ & 0.908 & \textbf{0.896} & 1.21 & 1.2 & 1.25 & 2.33 & 1.23 & 1.61 & 1.34 \\
vRMSE~$t{+}32$~$\downarrow$ & \textbf{0.986} & 1.09 & 1.35 & 2.78 & 1.33 & 2.51 & 1.52 & 1.6 & 1.48 \\
vRMSE~$t{+}\mathrm{max}$~$\downarrow$ & \textbf{1.1} & 1.28 & 1.82 & 10.9 & 2.29 & 3.77 & 2.63 & 2.27 & 1.94 \\
\bottomrule
\end{tabular}}}%
\typeout{[compact] compact_all_3: wd=\the\wd0 ht=\the\ht0 dp=\the\dp0 linewidth=\the\linewidth textheight=\the\textheight}%
\ifdim\wd0>\linewidth \resizebox{\linewidth}{!}{\box0}\else \box0\relax\fi

\end{table}

\clearpage

\section{Interview study design}
\label{app:expert-study}

This appendix documents the formative interviews reported in \autoref{sec:expert-study}. We used the COREQ checklist~\citep{tong2007consolidated} to organize the reporting of recruitment, interviews, and analysis.

\subsection{Research team and reflexivity}
\label{app:expert-study-team}

Dennis G. Wilson and Stefania Druga conducted the interviews, separately or together. Both worked on \method{}. The invitation and interview materials described the study as an effort to understand current modeling practice and what would make AI-assisted simulation credible and useful. Some participants were already professional contacts, and prior exposure to \method{} varied. Interviewers' involvement in the project and these prior relationships may have influenced what participants chose to emphasize. The synthesis retains skeptical responses and differences in preferences alongside positive feedback. \autoref{app:expert-study-coding} describes the AI-assisted coding procedure.

\subsection{Recruitment and participants}
\label{app:expert-study-participants}

The team sought researchers whose work involved computational modeling, simulation, or related scientific workflows. Recruitment included direct email invitations through the team's professional contacts. The interviews covered the physical and environmental sciences, the life sciences, and cross-disciplinary scientific workflows. We present broad domain groupings to limit the risk of identifying individuals.

Across nine coded interviews held from 30 September to 9 November 2026, 13 distinct experts participated. We verified attendance by cross-checking email correspondence, calendar invitations, and meeting records. One additional consultation fell outside the formal study and was excluded from the coded corpus. Invitation and non-participation totals, compensation, and participant demographics were not recorded uniformly across sessions.

\subsection{Interview protocol}
\label{app:expert-study-protocol}

Six interviews involved one expert each. Of the three group interviews, one involved two experts and two involved three experts each. One expert attended both an individual and a group interview, accounting for 14 attendances by 13 people. The corpus contains 10 transcript documents because one group interview has two transcript versions. We treated those versions as a single interview and attributed passages with merged speakers to the group when individual attribution was uncertain.

Semi-structured discussions took place in English. The records include remote sessions on Google Meet and a group session with both in-person and remote participation. Eight of the nine interviews have a single comparable transcript duration (one two-segment record is excluded); these durations range from 34 to 84 minutes, with a median of 54 minutes, rounded to the nearest minute.

The guide asked researchers about (1) their current modeling workflow and its bottlenecks, (2) their use and verification of AI tools, (3) questions and data they might bring to \method{}, (4) the artifacts and evidence they would need before using a result, and (5) where they would want to provide input, inspect progress, or intervene. Depending on the discussion and prior exposure, materials included slides, recorded examples, and a browser demonstration. Participants could discuss their own applications and data needs at a general level. Demonstrations varied in content and format. The study used machine-generated transcripts, and coding covered the full transcript corpus.

\subsection{Ethics and consent}
\label{app:expert-study-ethics}

Salus IRB determined the study exempt from IRB review under 45 CFR 46.104(d)(2)(ii) and (d)(3)(i)(B) (Salus Number 26700, 24 August 2026). Participant labels were pseudonymized in the coding records. The manuscript reports themes and attributes transcript quotes by broad research domain rather than individual speaker. The recordings and full transcripts remain private. Participants consented to recording and transcription before each session and reviewed the quoted excerpts included in this manuscript. See \autoref{app:expert-study-protocol} for transcription and \autoref{app:expert-study-coding} for the use of AI in analysis.

\subsection{Coding procedure}
\label{app:expert-study-coding}

We coded excerpts in Taguette. A highlight could cover part of a turn or several related statements, and a passage could receive multiple codes. In one primary coding pass, the research team used OpenAI Codex to help apply structured codes and consolidate the coded excerpts. The pass retained earlier annotations and added codes for distinctions missing from the original labels. Some machine-generated transcripts merged speakers within a turn. Passages with uncertain attribution contributed at the level of the interview record. Independent double-coding and formal reconciliation were not performed. Document-level code counts reflect multi-code highlights across the ten transcript documents, including both transcript versions of one group interview.

\subsection{Analysis}
\label{app:expert-study-analysis}

We compared excerpts within and across interview records, grouped related codes into design themes, and examined cases that qualified a recurring pattern. We treated group interviews as single records and combined evidence from the two versions of the same discussion. We used the interview record as the unit of synthesis and report themes descriptively. The corpus was bounded by the available interviews. Saturation was unassessed.

Five themes informed the design implications in \autoref{tab:design_implications}: separating mechanism from fit, explaining scientific changes, supporting independent reconstruction, making steering and history optional, and automating sweeps while leaving scientific judgment to researchers. AI-assisted analysis supported theme extraction from the Taguette annotations and codebook, and the research team checked supporting passages against the export. Researchers differed in whether a visual match was sufficient, what evidence they needed to use a model, and how much exploratory history they wanted to inspect. Requests involving unpublished data inform the follow-up studies in \autoref{sec:discussion}.

These findings describe researchers' needs and expectations within this corpus. Performance in the proposed tasks, adoption, and differences between scientific fields require separate evidence. The interview procedure is described above. Illustrative quotes appear in \autoref{tab:interview-themes}.

\begin{figure}[!htbp]
\centering
\includegraphics[width=\linewidth]{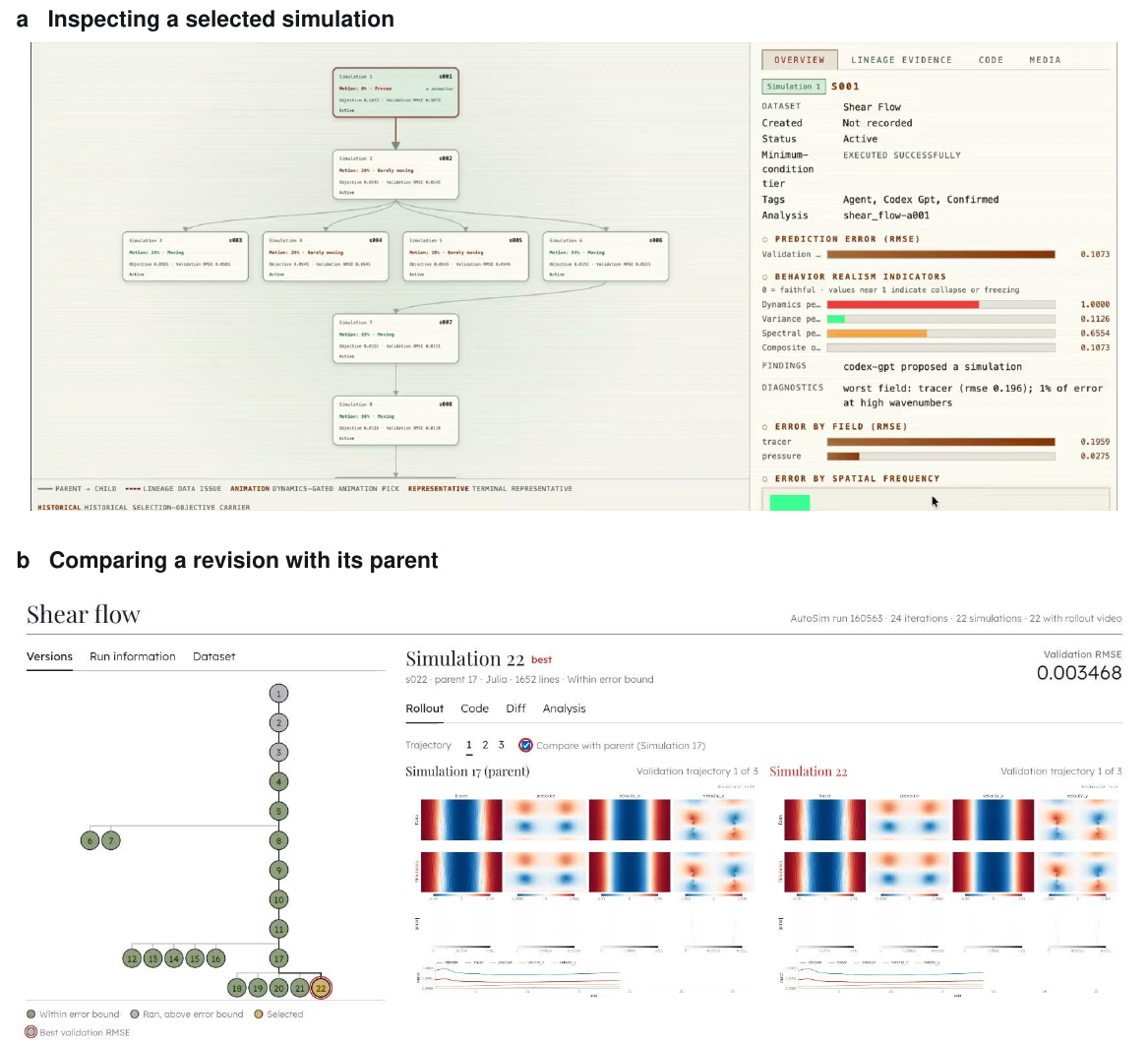}
\caption{Two archived views of the \method{} browser interface on shear flow. \textbf{a}, Selecting a simulation exposes its position in the search tree and its diagnostics. \textbf{b}, A later viewer shows the selected simulation (22) beside its parent (17) on the same validation trajectory. This second viewer was used in the expert interviews to demonstrate \method{}.}
\label{fig:expert-interfaces}
\end{figure}

\begin{figure}[!htbp]
\centering
\includegraphics[width=\linewidth]{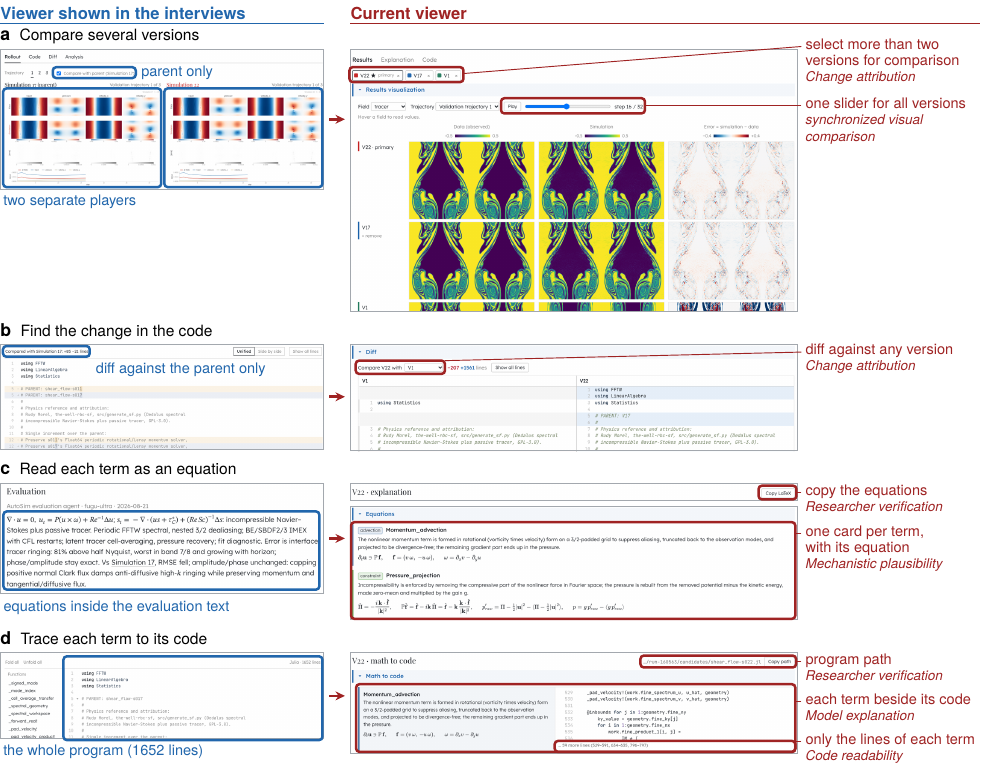}
\caption{\textbf{From the viewer shown in the interviews to the current \method{} viewer.}
Both columns show the same \dsShearFlow{} search (22 versions) with version 22 selected and its parent, version 17; the current viewer adds version 1. Blue boxes mark the interview viewer. Red boxes mark changes made after the interviews, with the interview code (\autoref{tab:interview-themes}) or recurring request they answer in italics. \textbf{a}, Compare several versions with one playback slider. \textbf{b}, Diff the code against any version. \textbf{c}, Read each term of the model as an equation. \textbf{d}, Trace each term to its lines of code. The equations and mappings were generated after the run with \texttt{autosim analyze}. The current viewer was built after the interviews and awaits participant evaluation.}
\label{fig:viewer_comparison}
\end{figure}

Four practical needs cut across the five themes in \autoref{tab:interview-themes}. Workflow fit was coded in 9 of 10 transcript documents. Trust calibration and researcher verification were each coded in 6, change attribution in 7, and inspecting failed runs in 5. Supporting passages linked portability to exportable code, scrutiny to the stakes of a decision, and isolated ablations to uncertain baselines under sparse observations. Some researchers wanted to revisit failed branches for unexpected behavior; others preferred to start with the selected model. These counts describe documents bearing each code. The ten documents include two versions of one interview, and a document can contribute to several codes. \autoref{tab:design_implications} gives the design implications. \autoref{tab:coverage_matrix} distinguishes what the original \method{} UI (\autoref{fig:expert-interfaces}) and the updated interactive viewer (\autoref{fig:viewer_comparison}) support from work still proposed. \autoref{tab:codebook} gives the 47 structured codebook entries, including parent categories.

\begin{table}[!htbp]
\centering
\caption{Themes from the formative expert interviews and proposed design implications. Codes are representative of supporting passages.}
\label{tab:design_implications}
\small
\setlength{\tabcolsep}{4pt}
\edef\expertThemeWidth{\the\dimexpr.170\linewidth\relax}
\edef\expertCodeWidth{\the\dimexpr.182\linewidth\relax}
\edef\expertDefinitionWidth{\the\dimexpr.259\linewidth\relax}
\edef\expertCodeBlockWidth{\the\dimexpr\expertCodeWidth+\expertDefinitionWidth+2\tabcolsep\relax}
\edef\expertImplicationWidth{\the\dimexpr\linewidth-\expertThemeWidth-\expertCodeBlockWidth-4\tabcolsep\relax}
\newcommand{\expertCodeRows}[1]{%
  \renewcommand{\arraystretch}{1.18}%
  \setlength{\extrarowheight}{2pt}%
  \begin{tabular}{@{}>{\raggedright\arraybackslash}m{\expertCodeWidth}
                       >{\raggedright\arraybackslash}m{\expertDefinitionWidth}@{}}
    #1
  \end{tabular}%
}
\begin{tabular}{@{}>{\raggedright\arraybackslash}m{\expertThemeWidth}
                   l l@{}}
\rowcolor[rgb]{0.62353,0.13725,0.13725}
\textcolor{white}{\textbf{Theme}} &
\expertCodeRows{\rowcolor[rgb]{0.62353,0.13725,0.13725} \textcolor{white}{\textbf{Code}} & \textcolor{white}{\textbf{Definition}} \tabularnewline} &
\textcolor{white}{\textbf{Design implication}} \tabularnewline
\textbf{Separate mechanism from fit} &
\expertCodeRows{%
  \rowcolor[rgb]{0.93333,0.95294,0.97647} \textit{Mechanistic plausibility} & Judging whether model terms or structure make scientific sense alongside fit. \tabularnewline
  \rowcolor[gray]{1} \textit{Model explanation} & Mapping a version's equations and numerics to code. \tabularnewline
} &
\parbox[c]{\expertImplicationWidth}{\raggedright Show equations and assumptions beside fit metrics. Report plausibility separately and state whether the task calls for prediction or explanation.} \tabularnewline
\specialrule{0.35pt}{0pt}{0pt}
\textbf{Explain scientific changes} &
\expertCodeRows{%
  \rowcolor[rgb]{0.93333,0.95294,0.97647} \textit{Change attribution} & Identifying what changed between versions and its effect. \tabularnewline
  \rowcolor[gray]{1} \textit{Code readability} & Assessing how much generated code a reviewer must read. \tabularnewline
} &
\parbox[c]{\expertImplicationWidth}{\raggedright Name the changed mechanism, term, or boundary condition. Link to code and a matched comparison; note whether the effect was isolated.} \tabularnewline
\specialrule{0.35pt}{0pt}{0pt}
\textbf{Support independent reconstruction} &
\expertCodeRows{%
  \rowcolor[rgb]{0.93333,0.95294,0.97647} \textit{Held-out tests} & Testing on independent data or experiments unused in fitting. \tabularnewline
  \rowcolor[gray]{1} \textit{Researcher verification} & Re-deriving, rerunning, or reviewing a model before accepting it. \tabularnewline
  \rowcolor[rgb]{0.93333,0.95294,0.97647} \textit{Reference data} & Assessing the source and independence of data used for validation. \tabularnewline
} &
\parbox[c]{\expertImplicationWidth}{\raggedright Keep held-out tests separate from fitting and steering. Export equations, fitted values, units, initial and boundary conditions, and solver settings so researchers can rebuild or rerun the model.} \tabularnewline
\specialrule{0.35pt}{0pt}{0pt}
\textbf{Make steering and history optional} &
\expertCodeRows{%
  \rowcolor[gray]{1} \textit{Run guidance} & Steering during or after a run and choosing when to check in. \tabularnewline
  \rowcolor[rgb]{0.93333,0.95294,0.97647} \textit{Failed runs} & Accessing failed versions and the reasons they failed. \tabularnewline
  \rowcolor[gray]{1} \textit{Level of abstraction} & Choosing model complexity, simplifying terms, or selecting primitives. \tabularnewline
} &
\parbox[c]{\expertImplicationWidth}{\raggedright Lead with the selected result. Make checkpoints, simplification decisions, and failed branches available on demand; save changed assumptions as a new run.} \tabularnewline
\specialrule{0.35pt}{0pt}{0pt}
\textbf{Automate sweeps, retain scientific judgment} &
\expertCodeRows{%
  \rowcolor[rgb]{0.93333,0.95294,0.97647} \textit{Division of labor} & Dividing work between the researcher and AI. \tabularnewline
  \rowcolor[gray]{1} \textit{Use case} & Identifying a concrete use for \method{} in the researcher's work. \tabularnewline
} &
\parbox[c]{\expertImplicationWidth}{\raggedright Let researchers set the question, allowed search space, and success criteria. Automate the sweep and leave room for interpretation and a next test.} \tabularnewline
\specialrule{0.35pt}{0pt}{0pt}
\end{tabular}
\end{table}

\begin{table}[!htbp]
\centering\small
\caption{Coverage of the five interview themes in the original \method{} UI and the updated interactive viewer. The final column identifies proposed extensions.}
\label{tab:coverage_matrix}
\setlength{\tabcolsep}{3pt}\renewcommand{\arraystretch}{1.15}
\begin{tabularx}{\linewidth}{>{\raggedright\arraybackslash}p{.17\linewidth}*{3}{>{\raggedright\arraybackslash}X}}
\rowcolor[rgb]{0.62353,0.13725,0.13725}
\textcolor{white}{\textbf{Theme}} & \textcolor{white}{\textbf{Original \method{} UI}} & \textcolor{white}{\textbf{Interactive viewer}} & \textcolor{white}{\textbf{Proposed work}} \\
\rowcolor[rgb]{0.93333,0.95294,0.97647}
\textbf{Separate mechanism from fit} & Shows validation RMSE, per-field errors and spectral diagnostics alongside source code. & Displays each model term as a separate equation card beside fit metrics, and maps each term directly to its lines of code. & Structured mechanistic plausibility checks and independent verification of generated summaries. \\
\specialrule{0.35pt}{0pt}{0pt}
\textbf{Explain scientific changes} & Shows a selected version, its parent and a code diff. & Compares more than two versions on one synchronized playback slider, diffs any pair of versions, and isolates the code lines for each term. & Isolate changes to individual mechanisms or boundary rules through automated ablations. \\
\specialrule{0.35pt}{0pt}{0pt}
\rowcolor[rgb]{0.93333,0.95294,0.97647}
\textbf{Support independent reconstruction} & Exposes source code, rollout playback and validation diagnostics. & Exposes one-click LaTeX equation export, local program paths, and per-version rollout and diagnostic comparisons. & Test whether a second lab can reconstruct a model and check it against fresh observations. \\
\specialrule{0.35pt}{0pt}{0pt}
\textbf{Make steering and history optional} & Lets researchers select versions in the search tree. & Leads with the selected version while keeping the search tree, earlier branches, and run framing accessible on demand. & Add optional mid-run checkpoints, callbacks, and branching from revised assumptions. \\
\specialrule{0.35pt}{0pt}{0pt}
\rowcolor[rgb]{0.93333,0.95294,0.97647}
\textbf{Automate sweeps, retain scientific judgment} & Reports the outcome of a completed search. & Summarizes search outcomes and lets researchers compare candidate versions across metrics, rollouts, and equations to guide follow-up checks. & Support researcher-specified search bounds and approved model families up front. \\
\specialrule{0.35pt}{0pt}{0pt}
\end{tabularx}
\end{table}

\FloatBarrier

\begingroup
\small
\setlength{\tabcolsep}{4pt}
\renewcommand{\arraystretch}{1.03}
\begin{longtable}{>{\raggedright\arraybackslash}p{.34\linewidth}>{\raggedright\arraybackslash}p{\dimexpr.66\linewidth-4\tabcolsep\relax}}
\caption{Structured interview codebook. The six families include parent categories and their subcategories.}\label{tab:codebook}\\
\rowcolor[rgb]{0.62353,0.13725,0.13725}
\textcolor{white}{\textbf{Code}} & \textcolor{white}{\textbf{Definition}} \\
\endfirsthead
\rowcolor[rgb]{0.62353,0.13725,0.13725}
\textcolor{white}{\textbf{Code (continued)}} & \textcolor{white}{\textbf{Definition}} \\
\endhead
\specialrule{0.35pt}{0pt}{0pt}\endfoot
\rowcolor[rgb]{0.93333,0.95294,0.97647}
\textbf{Domain} & The participant's own research practice, independent of \method{} \\*
Practice & How they model and analyze today: change-run-inspect loop, sweeps, qualitative comparison, databases, publication habits \\
\rowcolor[rgb]{0.93333,0.95294,0.97647}
Practice\,/\,tooling & Languages, libraries, compute, run times, data volumes \\
Problem example & A concrete problem, dataset, or experiment that could be an \method{} case \\
\rowcolor[rgb]{0.93333,0.95294,0.97647}
Challenge & Difficulties today: ground truth, sparse data, parameter explosion, cost, literature overload, cross-discipline explanation, validation disputes \\
Evaluation & How the scientific domain judges a model today \\
\rowcolor[rgb]{0.93333,0.95294,0.97647}
Evaluation\,/\,qualitative & Visual inspection and pattern-level judgments \\
Evaluation\,/\,quantitative & Metrics, residuals, statistics, wanting a number \\
\rowcolor[rgb]{0.93333,0.95294,0.97647}
Evaluation\,/\,reference data & Status of observations, in situ, satellite, reanalysis, or simulation as truth; independence of validation data \\
Evaluation\,/\,prior knowledge & Checks against known physics, established models, previous papers \\
\specialrule{0.35pt}{0pt}{0pt}
\rowcolor[rgb]{0.93333,0.95294,0.97647}
\textbf{Trust} & Conditions for relying on a model from an automated system and general validation \\*
Known equations & Must know the equations and assumptions inside; no black box \\
\rowcolor[rgb]{0.93333,0.95294,0.97647}
Mechanistic plausibility & Judging whether a model is acceptable based on the scientific meaning of its structure or terms, alongside how well it fits the data \\
Held-out tests & Must pass tests, independent data, or new experiments it was not fit on \\
\rowcolor[rgb]{0.93333,0.95294,0.97647}
Researcher verification & Participant re-derives, re-runs, questions, or reviews before accepting \\
Comparison with established & Comparison with established models, previous papers, SOTA, or candidate models \\
\specialrule{0.35pt}{0pt}{0pt}
\rowcolor[rgb]{0.93333,0.95294,0.97647}
\textbf{Interpretability} & Understanding what a generated model contains and how it changed \\*
Model explanation & One version explained: equations and numerics mapped to code, where to tweak, confidence \\
\rowcolor[rgb]{0.93333,0.95294,0.97647}
Change attribution & What changed between versions and its effect: readable diffs, credit assignment, ablations \\
Level of abstraction & Model complexity versus human capacity; simplifying terms; choosing primitives \\
\rowcolor[rgb]{0.93333,0.95294,0.97647}
Failed runs & Access to failed versions and why they failed \\
Code readability & Code volume versus who reads it; review burden \\
\specialrule{0.35pt}{0pt}{0pt}
\rowcolor[rgb]{0.93333,0.95294,0.97647}
\textbf{Interaction} & How participants set up, steer, and receive results \\*
Setup\,/\,data & Data they would provide: type, format, volume, sparsity, raw versus preprocessed \\
\rowcolor[rgb]{0.93333,0.95294,0.97647}
Setup\,/\,data access & Data readiness and availability for sharing, who may use the data and for what purpose, and when it may be made public \\
Setup\,/\,prior knowledge & Existing models, code, papers, equations, or text given as a starting point \\
\rowcolor[rgb]{0.93333,0.95294,0.97647}
Setup\,/\,model scope & Which mechanisms, equation families, assumptions, or first principles the search should allow, require, or exclude \\
Setup\,/\,evaluation spec & Metrics, penalties, tests, targets, and toggles specified up front \\
\rowcolor[rgb]{0.93333,0.95294,0.97647}
Run guidance & Steering during or after a run; check-in cadence; perspectives after N iterations \\
Output form & Preferred representation of results \\
\rowcolor[rgb]{0.93333,0.95294,0.97647}
Output form\,/\,text & Text summaries and descriptions \\
Output form\,/\,timeseries & Time series or trajectories as the primary view \\
\rowcolor[rgb]{0.93333,0.95294,0.97647}
Output form\,/\,visual & Images, videos, error maps, diff views, tables and plots across versions \\
Output form\,/\,mathematical & Requests to see a model's equations, fitted parameter values, or other mathematical artifacts as part of the result \\
\rowcolor[rgb]{0.93333,0.95294,0.97647}
Workflow fit & Exportable code, languages, compute, notebooks versus web, collaboration \\
\specialrule{0.35pt}{0pt}{0pt}
\textbf{AI} & Experience with and stance toward AI tools \\*
\rowcolor[rgb]{0.93333,0.95294,0.97647}
Current use & Which AI tools they use now and for what \\
Trust calibration & How much they trust AI output and when they check \\
\rowcolor[rgb]{0.93333,0.95294,0.97647}
Limitations & Observed limitations of current models \\
Division of labor & Split of work between human and AI; human in the loop \\
\specialrule{0.35pt}{0pt}{0pt}
\rowcolor[rgb]{0.93333,0.95294,0.97647}
\textbf{Opportunity} & Envisioned value, applications, reactions \\*
Use case & A specific way they would use \method{} on their problem \\
\rowcolor[rgb]{0.93333,0.95294,0.97647}
Hypothesis & A hypothesis they hold or would test with the system \\
Discovery & Surprise, novelty, out-of-distribution results \\
\rowcolor[rgb]{0.93333,0.95294,0.97647}
Literature integration & Literature turned into model variants, with attribution \\
Community fit & Which communities would adopt it and what convinces them \\
\rowcolor[rgb]{0.93333,0.95294,0.97647}
Reaction & In vivo evaluative words about \method{} \\
\end{longtable}
\endgroup

\section{Author contributions}
\label{app:author-contributions}

D.W. developed the \method{} software, conducted the experiments, wrote the main text of the article, and created the figures.
R.L. advised on \method{} development, experimental setup, and the article's text and figures.
A.K. provided expert analysis of generated programs and contributed to the article text.
S.D. directed the development of \method{}, experiments, and article writing, wrote the expert study text, and contributed to the \method{} software, article text, and figure design.
All authors reviewed the manuscript.

\end{document}